\PassOptionsToPackage{table,dvipsnames}{xcolor}
\documentclass{article} % For LaTeX2e
\usepackage{iclr2027_conference,times}

\usepackage{amsmath,amsfonts,bm}

\def\eqref#1{equation~\ref{#1}}
\def\1{\bm{1}}

\DeclareMathAlphabet{\mathsfit}{\encodingdefault}{\sfdefault}{m}{sl}
\SetMathAlphabet{\mathsfit}{bold}{\encodingdefault}{\sfdefault}{bx}{n}

\usepackage[utf8]{inputenc}
\usepackage[T1]{fontenc}
\usepackage{microtype}
\usepackage{amsmath,amssymb,amsfonts}
\usepackage{textcomp}
\usepackage{graphicx}
\usepackage{booktabs}
\usepackage{tabularx}
\usepackage{array}
\usepackage{float}
\usepackage{caption}
\usepackage{subcaption}
\usepackage{xcolor}
\usepackage{url}
\usepackage[colorlinks=true,linkcolor=iclrNavy,citecolor=iclrNavy,urlcolor=iclrTeal]{hyperref}

\makeatletter
\def\@listi{\leftmargin1.5em \parsep 0pt \topsep 3.5pt \itemsep 2.2pt}
\def\@listii{\leftmargin1.4em \parsep 0pt \topsep 2pt \itemsep 1.5pt}
\makeatother

\usepackage{tikz}
\usetikzlibrary{positioning,shapes.geometric,arrows.meta,backgrounds,calc,shadows}
\definecolor{navyDark}{HTML}{1D3557}
\definecolor{navyMid}{HTML}{3B6E9C}
\definecolor{navyLight}{HTML}{EAF1F8}
\definecolor{tealDark}{HTML}{1E6B6B}
\definecolor{tealMid}{HTML}{2E8B8B}
\definecolor{tealLight}{HTML}{E7F4F3}
\definecolor{coralDark}{HTML}{B84A2E}
\definecolor{coralMid}{HTML}{D96846}
\definecolor{coralLight}{HTML}{FDF0EB}
\definecolor{amberDark}{HTML}{A86A14}
\definecolor{amberMid}{HTML}{D69E2E}
\definecolor{amberLight}{HTML}{FEF7E6}
\definecolor{plumDark}{HTML}{553C7B}
\definecolor{plumMid}{HTML}{7456A1}
\definecolor{plumLight}{HTML}{F3EFFA}
\definecolor{sageDark}{HTML}{2F6B4F}
\definecolor{sageMid}{HTML}{4B9471}
\definecolor{sageLight}{HTML}{EAF4EE}
\definecolor{slateInk}{HTML}{1A202C}
\definecolor{mutedGray}{HTML}{64748B}
\definecolor{borderGray}{HTML}{CBD5E0}

\definecolor{iclrNavy}{HTML}{1D3557}
\definecolor{iclrTeal}{HTML}{1E6B6B}
\definecolor{iclrRowTint}{HTML}{F4F7FA}

\renewcommand{\arraystretch}{1.15}

\title{Financial Time-Series Generation: A Systematic Survey of Taxonomy, Evaluation, Datasets, and Open Challenges}

\author{%
Yingxiao Zhang$^{1,2,\dagger}$, Jiaxin Duan$^{3,\dagger}$, Yue Zou$^{1,2}$, Ke Feng$^{1,*}$, Jing Xiao$^{4,*}$ \\
$^{1}$School of Software and Microelectronics, Peking University, Beijing, China \\
$^{2}$Pingan Bank Co., Ltd., Shenzhen, China \\
$^{3}$China Electronics Cloud Technology Co., Ltd., Beijing, China \\
$^{4}$Pingan Group Co., Ltd., Shenzhen, China \\
\textbf{GitHub:} \url{https://github.com/Lafitte1573/Awesome-FinTS-Generation}
}

\iclrfinalcopy

\begin{document}

\maketitle
% Override conference publication header for open-source preprint release
\lhead{Preprint. Accepted at \textit{npj Artificial Intelligence}.}
\begingroup
\renewcommand\thefootnote{}%
\footnotetext{$^{\dagger}$Equal contribution.}%
\footnotetext{$^{*}$Corresponding authors: \texttt{fengke@pku.edu.cn}, \texttt{xiaojing661@pingan.com.cn}.}%
\addtocounter{footnote}{-1}%
\endgroup

\begin{abstract}
The rapid advancement of generative artificial intelligence has catalyzed a paradigm shift in quantitative finance, transitioning from traditional point forecasting toward comprehensive financial time-series generation (FTSG) across extrapolation, imputation, and full-scale data synthesis. This transition is motivated by the critical need to simulate rare market regimes, reconstruct incomplete historical records, and produce privacy-preserving synthetic environments for stress testing and trading execution. However, empirical financial properties---including heavy tails, volatility clustering, non-stationarity, and regime shifts---pose severe hurdles for generic generative frameworks. In this systematic survey, we review 131 studies from 2021 to early 2026 to bridge the gap between machine learning capabilities and econometric validity. We introduce a two-level taxonomy structuring the domain across task formulations and algorithmic families, and establish a multi-dimensional evaluation protocol encompassing distributional fidelity, stylized facts preservation, and downstream utility. Furthermore, we catalog curated financial databases and benchmark suites while addressing empirical dataset construction pitfalls. Finally, we identify pivotal open challenges in causal representation learning, econometrically bounded modeling, and online adaptation under distribution shifts. This review provides a standardized roadmap for developing robust, domain-aligned financial generative models.
\end{abstract}

\section{Introduction}
\label{sec:1}

Time-series analysis (TSA)~\citep{hamilton1994time,box2015time} has long been a central pillar of quantitative finance~\citep{campbell1997econometrics,tsay2010analysis}, providing the mathematical foundation for modeling market dynamics, assessing risk, and pricing assets. Traditionally, TSA in finance was closely associated with forecasting~\citep{hyndman2021forecasting}: predicting the next price movement, the future volatility level, or the impending macroeconomic shift. Modern probabilistic forecasting goes beyond point estimates by quantifying predictive distributions and forecast uncertainty~\citep{gneiting2014probabilistic}. As the financial industry becomes increasingly data-driven and algorithmic, the demand has evolved from point estimation to the comprehensive generation of plausible market scenarios. This paradigm shift has given rise to Financial Time-Series Generation (FTSG), which extends conventional forecasting to include fully synthetic financial sequences~\citep{Time-GAN,wiese2020,naritomi2020data}, missing-data imputation~\citep{yoon2018gain,tashiro2021csdi,wang2024cwgain}, and probabilistic extrapolation of future financial trajectories~\citep{rasul2021timegrad}.

The motivation for FTSG is deeply rooted in the structural limitations of real-world financial data. Unlike text or images, financial markets are characterized by a low signal-to-noise ratio, extreme non-stationarity, and abrupt regime shifts triggered by geopolitical events or macroeconomic policy changes. Furthermore, empirical financial distributions frequently exhibit ``stylized facts'' such as heavy tails, volatility clustering, and leverage effects~\citep{cont2001empirical}. While historical data contains instances of these phenomena, critical events like market crashes or sudden liquidity droughts are inherently rare. Consequently, discriminative models trained solely on historical records often suffer from overfitting and fail to generalize during crises. FTSG can address this by creating high-fidelity---and, when trained with formal privacy controls, potentially privacy-preserving---synthetic data that can augment training sets, simulate counterfactual stress-testing scenarios, and train robust reinforcement learning agents in simulated environments.

Across the task taxonomy of this survey, we use \textbf{FTSG} to denote the umbrella research domain (Financial Time-Series Generation), while \textbf{FTSE}, \textbf{FTSI}, and \textbf{FTSS} denote the three task-level formulations for extrapolation, imputation, and synthesis, respectively. This terminology is used consistently throughout the paper and is summarized again in the Problem Formulation and Taxonomy and Applications sections.

\begin{figure}[t]
\centering
\resizebox{\textwidth}{!}{\input{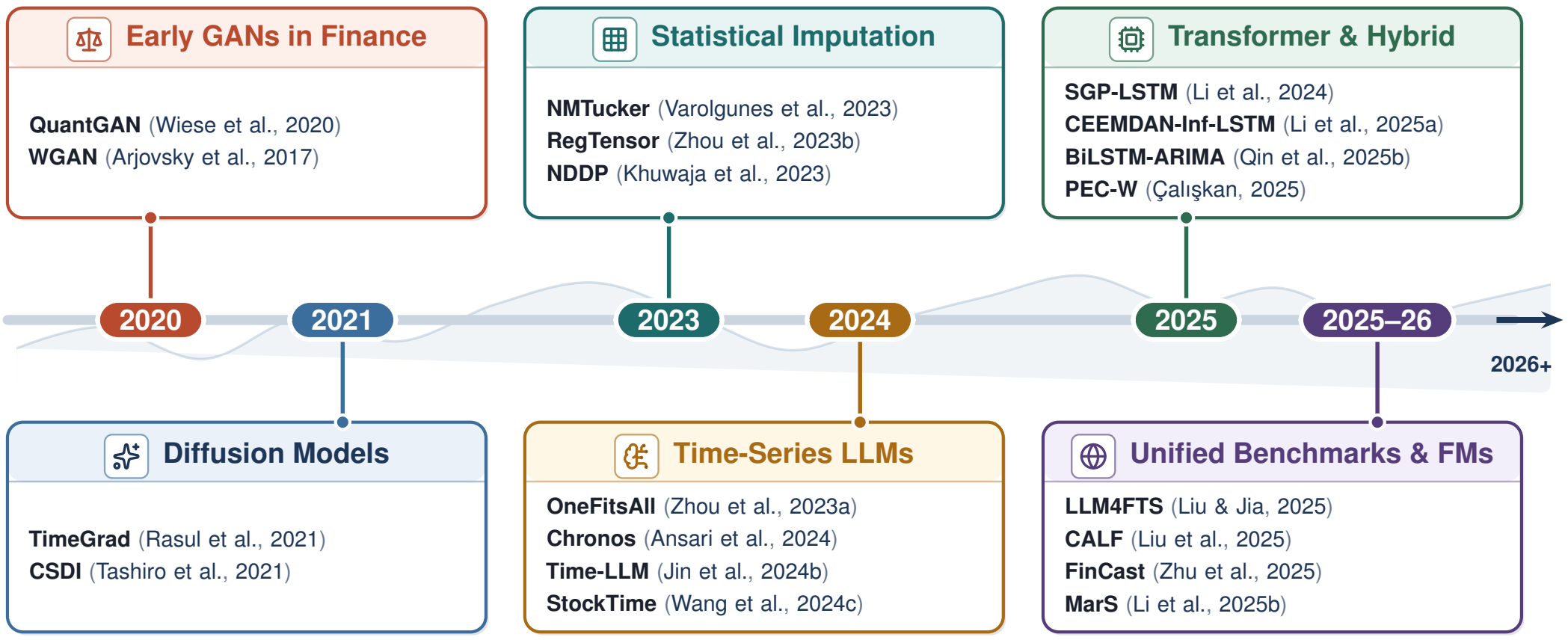}}
\caption{\textbf{Evolution of financial time-series generation (2020--early 2026).} Representative milestones along the paradigm trajectory from early adversarial generators (QuantGAN, WGAN) and score/diffusion models (TimeGrad, CSDI) to statistical tensor imputation (NMTucker, RegTensor, NDDP), adapted time-series LLMs (OneFitsAll, Chronos, Time-LLM, StockTime), hybrid Transformer architectures, and unified benchmarks and large market models (LLM4FTS, CALF, FinCast, MarS).}
\label{fig:timeline}
\end{figure}

Generative AI has rapidly entered financial modeling, as illustrated in Figure~\ref{fig:timeline}. The main families include generative adversarial networks (GANs)~\citep{goodfellow2014gan,Time-GAN,wiese2020,naritomi2020data}, denoising diffusion probabilistic models (DDPMs)~\citep{ho2020ddpm,rasul2021timegrad}, Transformers~\citep{vaswani2017attention} and large language models (LLMs)~\citep{brown2020language,jin2024timellm,ansari2024chronos}. These developments, together with their financial adaptations, have produced a fragmented and rapidly expanding body of literature. Zhang et al.~\citep{Survey1} survey LLMs for time series, while Liang et al.~\citep{Survey2} review time-series foundation models. Kim et al.~\citep{Survey3} and Kong et al.~\citep{Survey4} review deep time-series forecasting architectures, and Nie et al.~\citep{FinSurvey1} and Arsenault et al.~\citep{FinSurvey3} review financial-AI applications. While these surveys help map parts of the literature, they leave four key task- and evaluation-oriented gaps:
\begin{enumerate}
    \item \textbf{Forecasting-centric task skew.} Most existing surveys remain heavily skewed toward forecasting (extrapolation) and classification, often treating generation merely as an auxiliary data augmentation step rather than a standalone class of problems encompassing synthesis and imputation.
    \item \textbf{Architecture- rather than formulation-driven organization.} The reviews by Zhang et al.~\citep{Survey1} and Liang et al.~\citep{Survey2} are organized primarily around model families and representation-learning components, whereas Kim et al.~\citep{Survey3}, Kong et al.~\citep{Survey4}, Nie et al.~\citep{FinSurvey1}, and Arsenault et al.~\citep{FinSurvey3} emphasize architectures or application domains; this organization obscures differences in task formulation, supervision signals, and conditioning contexts.
    \item \textbf{Lack of systematic evaluation protocols.} Assessing a synthetic financial sequence requires moving beyond generic point-wise error metrics (like MSE or MAE) to evaluate cross-sectional dependence, tail-risk preservation, and downstream utility---areas where current surveys offer little standardization or critical synthesis.
    \item \textbf{Scarcity of resource-oriented financial benchmark catalogs.} Existing reviews rarely inventory financial generation benchmarks, public datasets, and the practical biases (e.g., survivorship bias) that affect empirical financial research.
\end{enumerate}

To substantiate these gaps concretely, Table~\ref{tab:related_surveys} positions our survey against the six prior surveys cited above along five explicit dimensions: task coverage (whether each of the three FTSG sub-tasks---extrapolation (FTSE), imputation (FTSI), and synthesis (FTSS)---is treated as a first-class topic), evaluation treatment (whether a multi-dimensional protocol is provided, beyond per-paper metric tables), dataset cataloging (whether FTSG-relevant financial benchmarks are systematically inventoried), number of references in the bibliography (coded approximately from the available versions), and time window of coverage. Our coding suggests that no prior survey jointly covers all three FTSG sub-tasks with a dedicated evaluation protocol and a curated financial dataset catalog; each gap maps directly to a corresponding contribution below.

To address these gaps, this paper provides a systematic, evaluation-oriented survey of FTSG at the intersection of generative AI and financial econometrics over the past five years (2021--early 2026), elevating the discourse from literature enumeration to structured problem formulation and benchmarking. Our contributions are fourfold:
\begin{itemize}
    \item \textbf{Two-level task--technique taxonomy.} By systematically reviewing 131 studies published in 2021--early 2026, we develop a hierarchical classification system that decouples the \textit{what} (extrapolation, imputation, and synthesis) from the \textit{how} (statistical, deep discriminative, GAN, diffusion, and foundation-model approaches), enabling a clearer mapping of generative techniques to financial use cases.
    \item \textbf{Multi-dimensional evaluation framework.} We establish a systematic evaluation protocol for FTSG that moves beyond generic reconstruction metrics to encompass distributional fidelity, stylized-facts preservation, downstream utility, privacy compliance, and robustness to regime shifts.
    \item \textbf{Curated datasets, APIs, and benchmarks.} We compile and categorize public data resources, institutional repositories, developer APIs, and emerging benchmark suites---including FinTSB~\citep{hu2025fintsb} and TFB~\citep{TFB}---specifically relevant to financial generation, alongside practical pitfalls in dataset construction.
    \item \textbf{Open challenges and research roadmap.} We synthesize unresolved bottlenecks in financial validity and outline actionable future directions, including causal and invariant representation learning, econometrically bounded generation, multimodal synthesis, and online adaptation.
\end{itemize}

\paragraph{Paper Organization.}
Section~\ref{sec:methods} details our systematic literature retrieval strategy and PRISMA-compliant screening protocol~\citep{page2021prisma}. Section~\ref{sec:taxonomy} formalizes the FTSG problem and introduces our two-level task--technique taxonomy. Sections~\ref{sec:extrapolation}, \ref{sec:imputation}, and \ref{sec:synthesis} provide in-depth methodological syntheses of financial time-series extrapolation, imputation, and synthesis, respectively. Section~\ref{sec:applications} maps these generative capabilities to downstream quantitative finance workflows, followed by our multi-dimensional evaluation framework in Section~\ref{sec:evaluation} and curated public datasets and benchmarks in Section~\ref{sec:datasets}. Finally, Section~\ref{sec:challenges} discusses open challenges and future research directions, and Section~\ref{sec:conclusion} concludes the survey.

\begin{table}[t]
\centering
\scriptsize
\caption{Comparison of this survey with the six prior surveys cited in the literature comparison. \textbf{FTSE/FTSI/FTSS} columns use \checkmark/\texttimes\ for whether the sub-task is a first-class topic ($\triangle$ = mentioned but no dedicated section). \textbf{Eval.} distinguishes a unified \emph{protocol} from per-paper \emph{metrics}. \textbf{Datasets} indicates whether financial benchmarks are inventoried. \textbf{\# refs} is the count of references cited in each survey. \textbf{Window} is the publication-year range of each survey's references.}
\label{tab:related_surveys}
\renewcommand{\arraystretch}{1.18}
\begin{tabular}{l c c c l l c l}
\toprule
\textbf{Survey} & \textbf{FTSE} & \textbf{FTSI} & \textbf{FTSS} & \textbf{Eval.} & \textbf{Datasets} & \textbf{\# refs} & \textbf{Window} \\
\midrule
Zhang et al.~\citep{Survey1}            & \checkmark & \texttimes & \texttimes & None    & Multimodal TS & 93  & 2005--2024 \\
Liang et al.~\citep{Survey2}            & \checkmark & $\triangle$ & \texttimes & None    & General TS        & 123 & 2017--2024 \\
Kim et al.~\citep{Survey3}            & \checkmark & \texttimes & \texttimes & Metrics & General TS    & 287 & 2000--2024 \\
Kong et al.~\citep{Survey4}            & \checkmark & \texttimes & \texttimes & Metrics & General TS    & 285 & 2000--2024 \\
Nie et al.~\citep{FinSurvey1}         & \checkmark & \texttimes & \texttimes & Metrics & Financial NLP     & 318 & 2001--2024 \\
Arsenault et al.~\citep{FinSurvey3}         & \checkmark & \texttimes & \texttimes & Metrics & Financial TS      & 115 & 2018--2023 \\
\midrule
\textbf{This survey}      & \checkmark & \checkmark & \checkmark & \textbf{Protocol} & \textbf{Financial TS} & \textbf{131} & \textbf{2021--early 2026} \\
\bottomrule
\end{tabular}
\end{table}

\section{Survey Methodology}
\label{sec:methods}

To ensure reproducibility, transparency, and comprehensiveness, we followed a systematic literature review methodology tailored to the intersection of artificial intelligence and quantitative finance, designed in accordance with the Preferred Reporting Items for Systematic Reviews and Meta-Analyses (PRISMA 2020) guidelines~\citep{page2021prisma}. This section outlines our protocols for literature retrieval, inclusion and exclusion criteria, data extraction, and taxonomy synthesis.

\subsection{Literature Retrieval Strategy}
Our primary objective was to capture state-of-the-art advancements in financial time-series generation, particularly focusing on the paradigm shift driven by generative AI over recent years:
\begin{itemize}
    \item \textbf{Search Databases:} We conducted exhaustive searches across premier academic databases and preprint repositories---Google Scholar, DBLP, Web of Science, Scopus, and arXiv---to ensure broad coverage of both peer-reviewed and cutting-edge unpublished works.
    \item \textbf{Boolean Query Construction:} We combined financial-domain, time-series, and generative-task terms via the primary Boolean string: (\textit{``financial time-series generation''} OR \textit{``synthetic financial data''} OR \textit{``market simulation generative model''}) AND (\textit{``financial diffusion model''} OR \textit{``financial GAN''} OR \textit{``time-series imputation finance''} OR \textit{``financial foundation models''}).
    \item \textbf{Time Window and Venues:} Given the rapid evolution of deep generative models, we restricted our primary search window to works published or uploaded between 2021 and early 2026 (including early-access articles and preprints), covering high-impact journals (e.g., \textit{Information Sciences}, \textit{Expert Systems with Applications}, \textit{Quantitative Finance}), top-tier computer science conferences (e.g., NeurIPS, ICML, ICLR, KDD, IJCAI), and highly cited arXiv preprints representing methodological breakthroughs.
\end{itemize}
After full-text screening, the final corpus comprises 131 studies, each assigned to a unique primary task category: extrapolation (54), imputation (29), and synthesis (47), plus one cross-cutting benchmark study. Multi-task or cross-cutting contributions are discussed in the relevant sections without double-counting in task-level comparison tables.

\subsection{Inclusion and Exclusion Criteria}
\begin{figure}[t]
\centering
\resizebox{\textwidth}{!}{\input{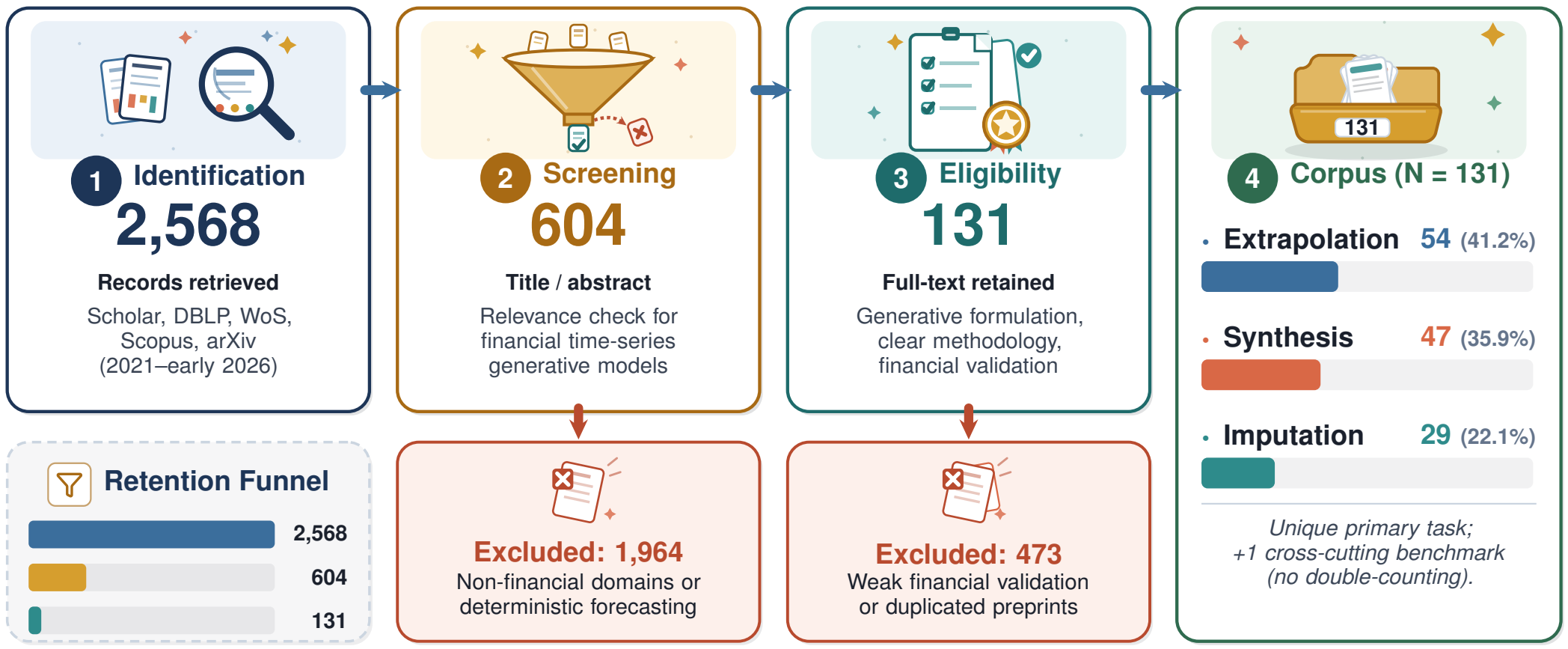}}
\caption{\textbf{PRISMA 2020 literature identification and screening pipeline.} Systematic retrieval across Google Scholar, DBLP, Web of Science, Scopus, and arXiv (2021--early 2026) yielded 2,568 initial records, narrowed via title/abstract screening (604 retained) and full-text eligibility assessment to a final corpus of 131 studies partitioned by primary task: extrapolation (54), synthesis (47), and imputation (29), plus one cross-cutting benchmark study.}
\label{fig:lit_dist}
\end{figure}

\begin{figure}[t]
\centering
\includegraphics[width=\textwidth]{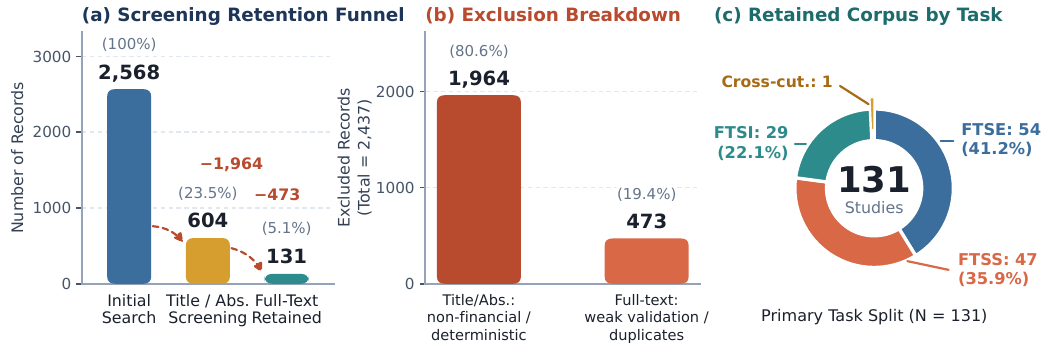}
\caption{\textbf{Quantitative breakdown of literature retrieval, screening, and corpus composition.} \textbf{(a)} Record retention across the three PRISMA 2020 stages (2,568 initial records $\rightarrow$ 604 after title/abstract screening $\rightarrow$ 131 retained after full-text review). \textbf{(b)} Distribution of the 2,437 excluded records by primary exclusion rationale across screening stages. \textbf{(c)} Unique primary task assignment of the 131 retained studies: Extrapolation (FTSE, 54), Synthesis/Simulation (FTSS, 47), Imputation (FTSI, 29), and one cross-cutting benchmark study (non-double-counted).}
\label{fig:retrieval_stats}
\end{figure}

As illustrated in Figures~\ref{fig:lit_dist} and~\ref{fig:retrieval_stats}, all retrieved papers underwent a two-stage screening process comprising title/abstract screening followed by full-text review against explicit eligibility criteria:
\begin{itemize}
    \item \textbf{Inclusion Criteria:} Studies were eligible when they (i) explicitly formulated or addressed the generation, imputation, or fully synthetic simulation of financial time-series data; (ii) proposed novel generative architectures specifically adapted for financial contexts; or (iii) established unified evaluation protocols, benchmarks, or datasets for synthetic financial data.
    \item \textbf{Exclusion Criteria:} We excluded (i) purely predictive or forecasting studies treating outputs strictly as deterministic point estimates without a generative, distributional, or probabilistic perspective; (ii) general time-series generation papers lacking an identifiable and empirically tested financial application (e.g., evaluated solely on weather or traffic data); and (iii) earlier surveys or methodologies that did not incorporate modern deep learning or generative AI techniques unless required for historical context.
\end{itemize}

\subsection{Data Extraction and Coding Protocol}
Two reviewers independently screened records and completed a structured extraction form; disagreements were resolved by discussion, consistent with PRISMA 2020 guidance~\citep{page2021prisma}. Each retained study was coded along five standardized fields:
\begin{itemize}
    \item \textbf{Task Type:} Whether the study addressed extrapolation, imputation, micro-level synthesis, or macro-level market simulation.
    \item \textbf{Model Family:} Classification into statistical or probabilistic models, discriminative deep learning, GAN-based, diffusion or score-based, or foundation-model / LLM-based paradigms.
    \item \textbf{Data Modality:} Univariate versus multivariate series, sampling frequency, and conditioning variables such as text or macroeconomic indicators.
    \item \textbf{Evaluation Metrics:} Quantitative and qualitative measures used to validate generated outputs, including MSE, Wasserstein distance, stylized facts, and downstream utility.
    \item \textbf{Code and Data Availability:} Whether authors released source code or evaluated on public benchmark datasets.
\end{itemize}

\subsection{Review Dimensions and Taxonomy Synthesis}
The extracted data were synthesized across Sections~\ref{sec:taxonomy}--\ref{sec:challenges} along six analytical dimensions:
\begin{enumerate}
    \item \textbf{Task Formulation:} Defining the mathematical boundaries and generative objectives of extrapolation, imputation, and synthesis (Section~\ref{sec:taxonomy}).
    \item \textbf{Model Design:} Examining how specific generative architectures address financial data challenges across extrapolation, imputation, and synthesis (Sections~\ref{sec:extrapolation}--\ref{sec:synthesis}).
    \item \textbf{Financial Applications:} Analyzing how generative outputs support downstream quantitative workflows (Section~\ref{sec:applications}).
    \item \textbf{Evaluation Protocol:} Assessing how financial realism, statistical fidelity, and empirical validity are quantified (Section~\ref{sec:evaluation}).
    \item \textbf{Datasets and Benchmarks:} Cataloging the public empirical foundations and dataset construction pitfalls (Section~\ref{sec:datasets}).
    \item \textbf{Open Challenges and Roadmap:} Identifying theoretical and practical bottlenecks requiring future research (Section~\ref{sec:challenges}).
\end{enumerate}
By adhering to this methodology, this survey transitions from literature enumeration to a systematic, evaluation-oriented resource paper with a reproducible basis for synthesis and critical appraisal.

\section{Problem Formulation and Taxonomy}
\label{sec:taxonomy}

\subsection{Problem Formulation and Setup}
\label{sec:problem_setup}

\definecolor{ColorExtrapolation}{RGB}{240, 245, 255}
\definecolor{ColorImputation}{RGB}{240, 255, 240}
\definecolor{ColorAugmentation}{RGB}{255, 245, 235}
\definecolor{BorderGray}{RGB}{180, 180, 180}

To establish a rigorous conceptual foundation, Figure~\ref{fig:taxonomy} presents a comprehensive two-level hierarchical taxonomy that structures the entire financial time-series generation landscape across task formulations and algorithmic families.
Let $\mathbf{X} = \{x_1, x_2, \dots, x_T\}$ denote a multivariate financial time series, where each $x_t \in \mathbb{R}^d$ represents a vector of financial variables (e.g., asset prices, returns, trading volumes, or limit order book states) at time step $t$. Financial time series are inherently stochastic, heavily influenced by non-stationary market regimes, and exhibit complex inter-variable dependencies.
The core objective of Financial Time-Series Generation (FTSG) is to learn a probabilistic generative model $P_\theta$ capable of producing synthetic sequences $\hat{\mathbf{X}}$ that capture both the marginal distributions and the temporal dynamics of the true data-generating process $P_{data}$.

\subsection{Task-Level Taxonomy}
\begin{figure}[t]
\centering
\includegraphics[width=\textwidth]{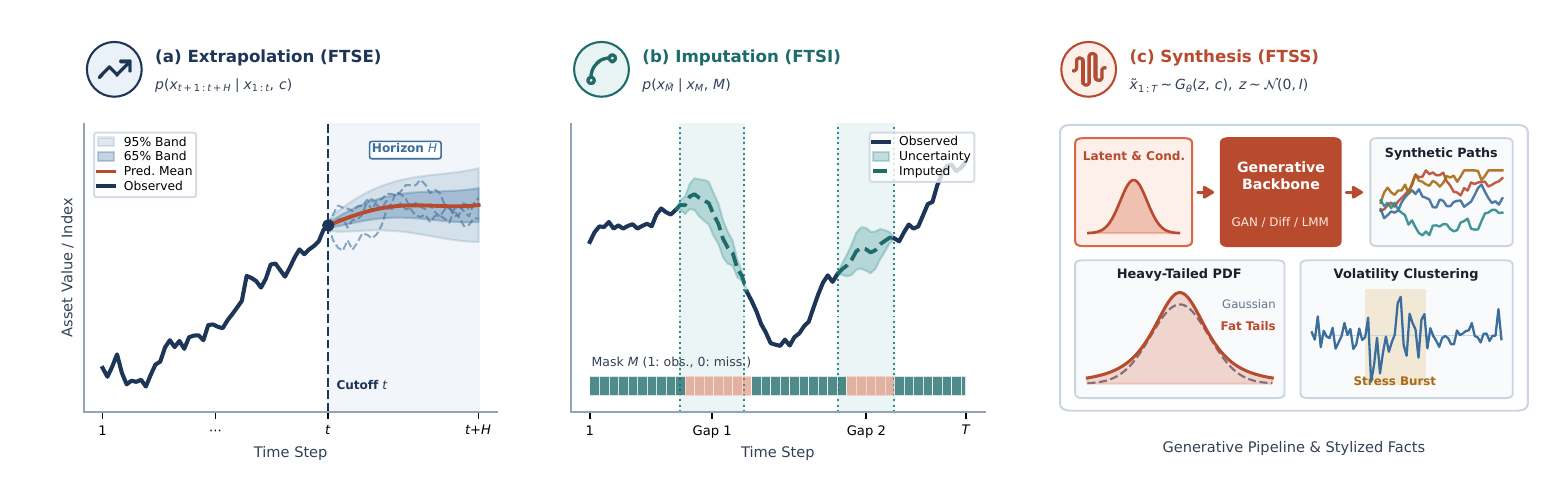}
\caption{\textbf{Structural comparison of core FTSG task formulations.} \textbf{(a) Extrapolation (FTSE):} conditional forward-looking continuation $p(x_{t+1:t+H} \mid x_{1:t}, c)$ producing probabilistic fan-chart predictive bands and plausible future trajectories beyond cutoff $t$. \textbf{(b) Imputation (FTSI):} bidirectional reconstruction $p(x_{\bar{M}} \mid x_M, M)$ of missing intervals guided by a binary observation mask $M$ and local/cross-sectional context. \textbf{(c) Synthesis (FTSS):} unconditional or condition-guided sampling $\tilde{x}_{1:T} \sim G_\theta(z, c)$ from latent noise $z \sim \mathcal{N}(0, I)$, targeting realistic financial stylized facts including heavy-tailed return distributions and volatility clustering.}
\label{fig:tasks}
\end{figure}

As illustrated in Figure~\ref{fig:tasks}, FTSG comprises three distinct problem formulations based on generation context:
\begin{enumerate}
    \item \textbf{Financial Time-Series Extrapolation (FTSE).} A conditional, forward-looking generation task: given a historical prefix $\mathbf{x}_{1:t}$, the goal is to generate future trajectories $\mathbf{x}_{t+1:T}$. The predictive distribution is modeled as $P(\mathbf{x}_{t+1:T} \mid \mathbf{x}_{1:t}; \theta) = \prod_{i=t+1}^{T} P(x_i \mid \mathbf{x}_{1:i-1}; \theta)$, encompassing probabilistic forecasting where the output is a set of plausible future paths rather than a single point estimate.
    \item \textbf{Financial Time-Series Imputation (FTSI).} A bidirectional, closed-format generation task: let $\mathbf{M} \in \{0, 1\}^T$ be a binary mask indicating missing values. Given an incomplete sequence with missing elements $\mathbf{x}_{miss} = \mathbf{x} \odot \mathbf{M}$ and observed elements $\mathbf{x}_{obs} = \mathbf{x} \odot (1-\mathbf{M})$, the objective is to reconstruct the missing data while preserving local and global statistical coherence: $P(\mathbf{x}_{miss} \mid \mathbf{x}_{obs}; \theta)$.
    \item \textbf{Financial Time-Series Synthesis (FTSS).} An unconditional or conditionally guided generation task aimed at creating entirely new data manifolds. The model learns to map a latent noise variable $\mathbf{z} \sim \mathcal{N}(0, \mathbf{I})$ (and optionally a condition $c$ such as market regime or volatility target) to a realistic sequence $\hat{\mathbf{X}} = G_{\theta}(\mathbf{z}, c)$, minimizing the divergence between the generated distribution $P_g$ and the real distribution $P_{data}$.
\end{enumerate}

\subsection{Technique-Level Taxonomy}
To map the rapid evolution of algorithmic approaches, the underlying generative techniques can be grouped into six families:
\begin{itemize}
    \item \textbf{Statistical and Probabilistic Methods:} Classical econometric approaches such as ARIMA~\citep{box1970} and GARCH~\citep{bollerslev1986garch}, which model conditional mean and variance under explicit parametric assumptions.
    \item \textbf{Discriminative Deep Sequence Models:} Recurrent neural networks (RNNs)~\citep{elman1990finding} and long short-term memory (LSTM) networks~\citep{hochreiter1997lstm} optimized via point-wise loss functions.
    \item \textbf{Adversarial Generative Models (GANs):} Generator--discriminator architectures~\citep{goodfellow2014gan}, including the Wasserstein GAN with gradient penalty (WGAN-GP)~\citep{arjovsky2017wgan,gulrajani2017wgangp}, that implicitly learn the data distribution.
    \item \textbf{Diffusion and Score-Based Models:} Denoising diffusion and score-matching frameworks~\citep{ho2020ddpm,song2019generative,song2021score} that learn to reverse a gradual noising process, offering stable training and high-fidelity distribution matching.
    \item \textbf{Foundation Models and LLM-Based Models:} Recent adaptations of large pre-trained Transformers~\citep{vaswani2017attention,brown2020language} to time series, represented by Chronos~\citep{ansari2024chronos}, OneFitsAll~\citep{zhou2023onefitsall}, and Time-LLM~\citep{jin2024timellm}.
    \item \textbf{Controllable and Multimodal Generative Models:} Frameworks such as TimeWeaver~\citep{narasimhan2024timeweaver}, T2S~\citep{T2S}, and dual-sourced text--time diffusion models~\citep{lozano2023dual} designed to generate sequences conditioned on textual instructions, macroeconomic indicators, or specific volatility regimes.
\end{itemize}

\begin{figure}[p]
\centering
\resizebox{\textwidth}{!}{\input{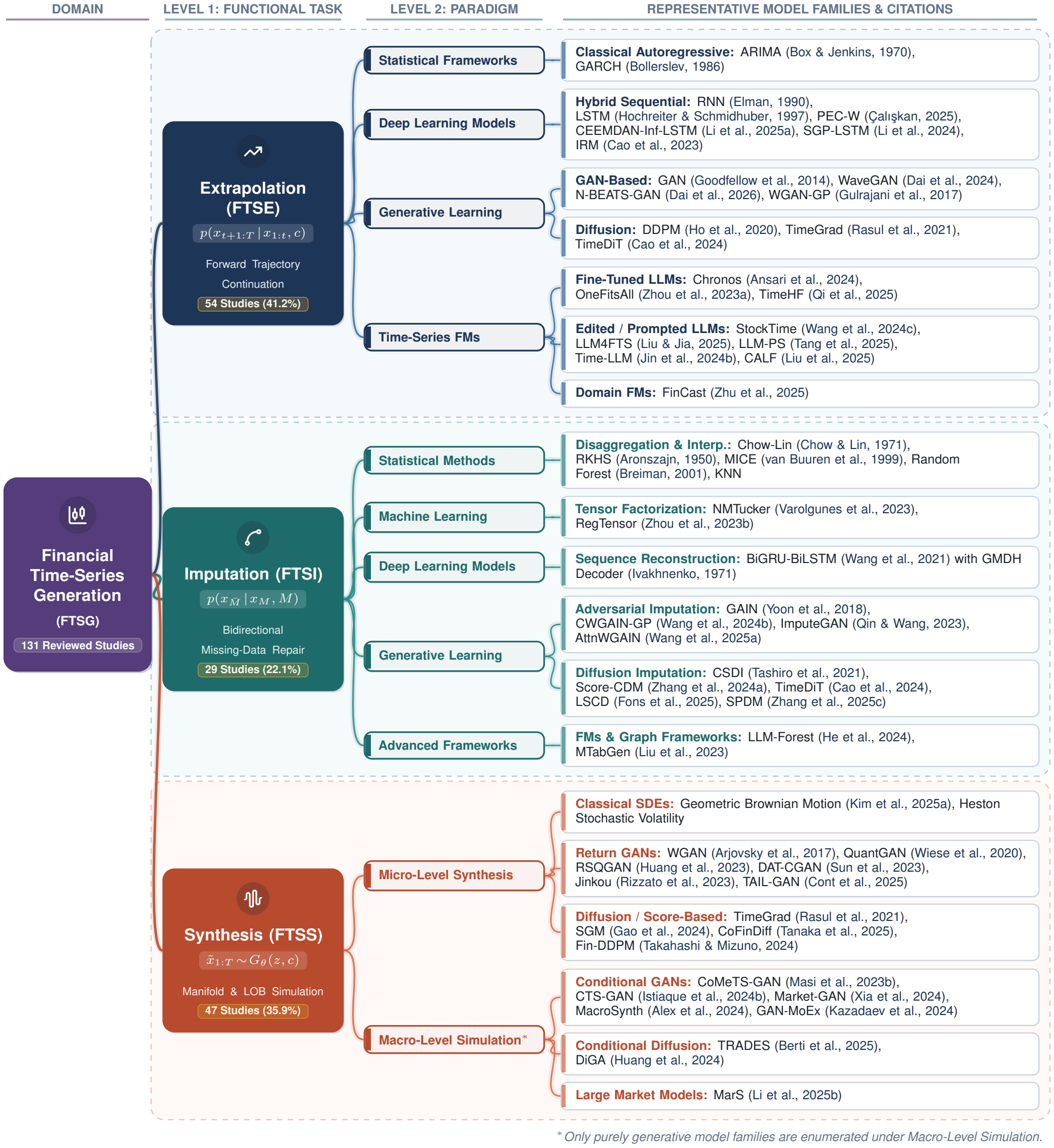}}
\caption{\textbf{Hierarchical two-level taxonomy of financial time-series generation (FTSG).} The taxonomy decouples functional task formulations---extrapolation (FTSE), imputation (FTSI), and synthesis (FTSS)---from underlying modeling paradigms spanning classical econometric frameworks, deep sequential networks, adversarial and diffusion models, and emerging time-series foundation models and large market simulators. The asterisk ($^*$) indicates that only purely generative model families are enumerated under macro-level simulation.}
\label{fig:taxonomy}
\end{figure}

The detailed classification of FTSG methods, organized by task and technique, is summarized in Figure~\ref{fig:taxonomy}.

\subsection{Mapping Tasks to Techniques}
Table~\ref{tab:mapping} provides a unified mapping of these tasks to the corresponding techniques, highlighting the evolution from deterministic prediction to flexible, scenario-based generative paradigms. Specifically, for the extrapolation task, the landscape spans from deep sequence architectures such as SGP-LSTM~\citep{SGP-LSTM1} that forecast prices and returns using deterministic metrics like MSE, to advanced diffusion and foundation models such as TimeGrad~\citep{rasul2021timegrad}, Chronos~\citep{ansari2024chronos}, and FinCast~\citep{zhu2025fincast}. These newer paradigms handle multivariate and multi-asset series, shifting the evaluation focus toward proper probabilistic scoring rules such as the continuous ranked probability score (CRPS)~\citep{gneiting2007strictly} and zero-shot capabilities. In the realm of imputation, missing fundamentals and prices are primarily addressed using tensor methods such as RegTensor~\citep{zhou2023regtensor} and diffusion models such as CSDI~\citep{tashiro2021csdi} and TimeDiT~\citep{cao2024timedit}, where performance is gauged by reconstruction error and temporal coherence. Finally, for data synthesis, generative frameworks such as QuantGAN~\citep{wiese2020} and CoFinDiff~\citep{tanaka2025cofindiff} are employed to simulate realistic returns, market scenarios, and complex limit order flows. Consequently, the evaluation criteria for synthesis shift entirely away from point-wise accuracy, prioritizing instead the preservation of stylized facts, distributional fidelity, and the practical downstream utility of the generated data.

\begin{table}[t]
\centering
\scriptsize
\caption{Unified Task-Technique-Evaluation Mapping for Financial Time-Series Generation.}
\label{tab:mapping}
\resizebox{\textwidth}{!}{
\begin{tabular}{p{2cm} p{2.5cm} p{5.5cm} p{2.5cm} p{3.5cm}}
\toprule
\textbf{Task} & \textbf{Model Family} & \textbf{Representative Approaches} & \textbf{Data Type} & \textbf{Primary Evaluation} \\
\midrule
\textbf{Extrapolation} & Deep Sequence & SGP-LSTM \citep{SGP-LSTM1} & Prices, Returns & MSE, Directional Accuracy \\
 & Diffusion Models & TimeGrad \citep{rasul2021timegrad} & Multivariate Series & CRPS, Predictive Likelihood \\
 & Foundation Models & Chronos \citep{ansari2024chronos}, FinCast \citep{zhu2025fincast} & Multi-asset & Zero-shot MSE, MAE \\
\midrule
\textbf{Imputation} & Tensor Methods & RegTensor \citep{zhou2023regtensor} & Fundamentals & Reconstruction Error \\
 & Diffusion Models & CSDI \citep{tashiro2021csdi}, TimeDiT \citep{cao2024timedit} & Missing Prices & Temporal Coherence \\
\midrule
\textbf{Synthesis} & GANs & QuantGAN \citep{wiese2020} & Returns & Stylized Facts \\
 & Diffusion Models & CoFinDiff \citep{tanaka2025cofindiff} & Scenarios & Distributional Fidelity \\
 & Controllable & Market-GAN \citep{xia2024market} & Order Flow (LOB) & Downstream Utility \\
\bottomrule
\end{tabular}
}
\end{table}

\section{Financial Time-Series Extrapolation}
\label{sec:extrapolation}

\subsection{Problem Characteristics}
\label{sec:extrapolation_overview}

Financial Time-Series Extrapolation (FTSE) is formally defined as the task of generating future trajectories $\mathbf{x}_{t+1:T}$ given a historical context $\mathbf{x}_{1:t}$. Unlike traditional point forecasting, modern FTSE is approached as a probabilistic conditional generation problem: learning the conditional distribution $p(\mathbf{x}_{t+1:T} | \mathbf{x}_{1:t})$ to capture the inherent uncertainty and multi-modal nature of financial markets. This shift acknowledges that financial markets are stochastic systems with complex, time-varying dynamics.

Four characteristics distinguish financial extrapolation from general sequence extrapolation:
\begin{itemize}
    \item \textbf{Causality constraint:} Future values must depend solely on past observations without any look-ahead bias, analogous to autoregressive language modeling over continuous, real-valued tokens.
    \item \textbf{Non-stationarity:} Financial time series exhibit time-varying statistical properties (e.g., changing volatility regimes and structural breaks), so the conditional distribution $p(\mathbf{x}_{t+1:T} | \mathbf{x}_{1:t})$ itself evolves over time and requires adaptation to distributional shifts.
    \item \textbf{Low signal-to-noise ratio:} Market data is dominated by stochastic noise, making it challenging to separate genuine predictive signals from random fluctuations and causing deterministic models to overfit.
    \item \textbf{High-dimensional dependencies:} In multivariate settings, assets exhibit complex cross-sectional dependencies (e.g., lead--lag relationships and sector correlations) that must be captured for coherent joint generation.
\end{itemize}

Formally, the objective is to learn a generator $G_\theta$ that maps the context $\mathbf{x}_{1:t}$ to a distribution over future sequences, often parameterized as a set of samples $\{\mathbf{x}_{t+1:T}^{(i)}\}_{i=1}^N$. The evaluation metrics extend beyond point-wise accuracy (e.g., MSE) to probabilistic scoring rules such as CRPS~\citep{gneiting2007strictly} and the energy score~\citep{gneiting2008assessing}, and domain-specific financial utility measures (e.g., portfolio returns, risk metrics).

\subsection{Classical and Hybrid Predictive Models}

Classical statistical frameworks have historically provided the mathematical bedrock for modeling financial time-series dynamics through rigorous probabilistic assumptions. A prominent example is the Auto-Regressive Integrated Moving Average (ARIMA) model \citep{box1970}, which explicitly formulates temporal dependencies by combining autoregressive (AR) processes, differencing (I) to achieve stationarity, and moving average (MA) components. For a given time series $y_t$, an $\text{ARIMA}(p, d, q)$ specification is mathematically expressed as:
\begin{equation}
\nabla^d y_t = c + \sum_{i=1}^p \phi_i \nabla^d y_{t-i} + \sum_{j=1}^q \theta_j \varepsilon_{t-j} + \varepsilon_t
\end{equation}
where $\nabla^d$ represents the $d$-th order difference operator, $\phi_i$ and $\theta_j$ are the AR and MA coefficients respectively, and $\varepsilon_t \sim \mathcal{N}(0, \sigma^2)$ acts as white noise. While ARIMA models are effective at isolating linear relationships, they inherently fail to encompass complex market phenomena such as volatility clustering and heavy-tailed distributions. To capture these time-varying variance dynamics, the generalized autoregressive conditional heteroskedasticity (GARCH) framework~\citep{bollerslev1986garch} was introduced. The conditional variance $\sigma_t^2$ in a $\text{GARCH}(p, q)$ model is iteratively defined by past squared innovations and past variances:
\begin{equation}
\sigma_t^2 = \omega + \sum_{i=1}^p \alpha_i \varepsilon_{t-i}^2 + \sum_{j=1}^q \beta_j \sigma_{t-j}^2
\end{equation}
where $\omega > 0$, $\alpha_i \ge 0$, and $\beta_j \ge 0$. Although extensions such as EGARCH~\citep{nelson1991egarch} further accommodate asymmetric leverage effects resulting from negative shocks, these purely parametric methods struggle to scale to high-dimensional dependencies and intricate non-linear patterns.

To address the constraints of classical statistical models, the field transitioned toward deep learning architectures, particularly recurrent neural networks (RNNs)~\citep{elman1990finding} and long short-term memory (LSTM) networks~\citep{hochreiter1997lstm}; recent financial applications include the hybrid models studied by Qin et al.~\citep{qin2025}, Li et al.~\citep{li2025ceemdan}, Caliskan~\citep{caliskan2025}, and Li et al.~\citep{SGP-LSTM1}. LSTMs leverage a sophisticated gating mechanism—comprising forget ($f_t$), input ($i_t$), and output ($o_t$) gates alongside a cell state ($C_t$) and hidden state ($h_t$)—to effectively capture long-range temporal dependencies without suffering from severe vanishing gradients:
\begin{align}
f_t &= \sigma(\mathbf{W}_f \cdot[h_{t-1}, x_t] + b_f) \\
i_t &= \sigma(\mathbf{W}_i \cdot [h_{t-1}, x_t] + b_i) \\
\tilde{C}_t &= \tanh(\mathbf{W}_C \cdot[h_{t-1}, x_t] + b_C) \\
C_t &= f_t \odot C_{t-1} + i_t \odot \tilde{C}_t \\
o_t &= \sigma(\mathbf{W}_o \cdot [h_{t-1}, x_t] + b_o) \\
h_t &= o_t \odot \tanh(C_t)
\end{align}
However, when standard LSTMs are optimized using traditional pointwise loss functions such as the Mean Squared Error (MSE), defined as $\mathcal{L}_{MSE} = \frac{1}{n} \sum_{i=1}^n (y_i - \hat{y}_i)^2$, they often overfit the ubiquitous noise present in financial data.

Consequently, recent literature has pivoted towards sophisticated hybrid strategies that couple deep learning backbones with domain-specific signal processing or invariant learning techniques to enhance robustness. Denoising-based hybrids, for example, incorporate explicit signal decomposition to systematically separate underlying predictive trends from stochastic market noise. The PEC-W model \citep{caliskan2025} leverages the discrete wavelet transform (DWT)~\citep{mallat1989theory} to split raw input series into multi-resolution scale and wavelet representations:
\begin{equation}
x(t) = \sum_k c_{J,k} \phi_{J,k}(t) + \sum_{j=1}^J \sum_k d_{j,k} \psi_{j,k}(t)
\end{equation}
where $\phi$ and $\psi$ denote the scaling and wavelet functions. These denoised approximation coefficients provide a cleaner input signal for the LSTM, a concept similarly explored by CEEMDAN (Complete Ensemble Empirical Mode Decomposition with Adaptive Noise)~\citep{torres2011complete}-Informer~\citep{zhou2021informer}-LSTM model of Li et al.~\citep{li2025ceemdan}, which decomposes the signal into intrinsic mode functions. Beyond denoising, feature engineering hybrids seek to automate the discovery of robust predictive inputs. The SGP-LSTM framework \citep{SGP-LSTM1} employs symbolic genetic programming~\citep{koza1992genetic} to iteratively evolve technical indicators, steering the search via a multi-objective fitness function that balances return, consistency, and predictive correlation (IC):
\begin{equation}
\text{Fitness} = \text{TopR} + \lambda_1 \times \text{Monotonicity} + \lambda_2 \times \text{IC}
\end{equation}
Finally, invariant learning hybrids target the problem of distributional shifts across varying market regimes. Building on invariant risk minimization (IRM)~\citep{arjovsky2019invariant}, Cao et al.~\citep{cao2023irm} propose a financial adaptation that enforces the extraction of representations that hold true regardless of whether the market is in a bullish, bearish, or sideways phase, minimizing an objective that penalizes environmental variance:
\begin{equation}
\mathcal{L}_{IRM} = \underbrace{R^e(\mathbf{w} \cdot \Phi)}_{\text{Empirical risk}} + \gamma \underbrace{\left\| \nabla_{\mathbf{w}|_{\mathbf{w}=1.0}} R^e(\mathbf{w} \cdot \Phi) \right\|_2^2}_{\text{Invariant penalty}}
\end{equation}
where $\Phi$ acts as the representation function and $\mathbf{w}$ is a linear classifier. Despite these multifaceted improvements, hybrid predictive architectures ultimately generate deterministic point forecasts, fundamentally limiting their capacity to model the full predictive distribution essential for robust financial scenario generation.

\subsection{Generative Models}

Recognizing the intrinsic limitations of deterministic forecasting, the paradigm of generative models shifts the focus toward learning the underlying data distribution $p(\mathbf{x})$ or the conditional probability $p(\mathbf{x}_{t+1:T}|\mathbf{x}_{1:t})$. This transition allows practitioners to sample multiple plausible future trajectories, accommodating the multi-modal uncertainty inherent in financial markets. Early financial studies adapted generative adversarial networks (GANs)~\citep{goodfellow2014gan}; examples include TimeGAN~\citep{Time-GAN} and the conditional GAN proposed by Naritomi and Adachi~\citep{naritomi2020data}. These models deploy a generator $G$ and a discriminator $D$ locked in a competitive minimax game. The generator synthesizes sequences from historical context $\mathbf{x}_{1:t}$ and a latent noise vector $\mathbf{z}$, while the discriminator attempts to distinguish real historical samples from the generated distributions:
\begin{equation}
\min_G \max_D \mathbb{E}_{\mathbf{x} \sim p_{data}}[\log D(\mathbf{x})] + \mathbb{E}_{\mathbf{z} \sim p_z}[\log(1 - D(G(\mathbf{z})))]
\end{equation}
While conceptually elegant, GANs can be difficult to train on volatile financial data, frequently suffering from mode collapse and unstable convergence. To mitigate these issues, specialized adaptations have been devised. WaveGAN \citep{dai2024wavegan} incorporates a multi-resolution DWT denoising mechanism combined with a Wasserstein GAN equipped with gradient penalty (WGAN-GP)~\citep{arjovsky2017wgan,gulrajani2017wgangp}. The WGAN-GP loss enforces a Lipschitz constraint to prevent vanishing gradients:
\begin{equation}
\mathcal{L}_{\text{WGAN-GP}} = \mathbb{E}_{\tilde{\mathbf{x}} \sim p_g}[D(\tilde{\mathbf{x}})] - \mathbb{E}_{\mathbf{x} \sim p_{data}}[D(\mathbf{x})] + \lambda \mathbb{E}_{\hat{\mathbf{x}} \sim p_{\hat{\mathbf{x}}}}[(\|\nabla_{\hat{\mathbf{x}}} D(\hat{\mathbf{x}})\|_2 - 1)^2]
\end{equation}
where $\hat{\mathbf{x}}$ represents a convex interpolation of real and generated instances. Concurrently, models like N-BEATS-GAN \citep{dai2026nbeats} fuse interpretable basis expansions \citep{oreshkin2020nbeats} with an adversarial framework, modeling future values as a sum of trend and seasonality bases $\hat{\mathbf{y}} = \sum_{i=1}^N \text{Basis}_i(\boldsymbol{\theta}_i)$. While these modifications enhance stability and interpretability, GANs often yield over-smoothed samples that fail to encapsulate the sharp, multi-modal nature of empirical return distributions.

To achieve higher fidelity in distribution matching, Denoising Diffusion Probabilistic Models (DDPMs) \citep{ho2020ddpm} have emerged as a more stable and expressive alternative. Diffusion frameworks systematically destroy structured data by injecting Gaussian noise over $T$ forward steps—$q(\mathbf{x}_t|\mathbf{x}_{t-1}) = \mathcal{N}(\mathbf{x}_t; \sqrt{1 - \beta_t}\mathbf{x}_{t-1}, \beta_t \mathbf{I})$—and then learn a parameterized reverse process $p_\theta(\mathbf{x}_{t-1}|\mathbf{x}_t) = \mathcal{N}(\mathbf{x}_{t-1}; \boldsymbol{\mu}_\theta(\mathbf{x}_t, t), \sigma_t^2 \mathbf{I})$ to reconstruct the signal. The optimization simplifies to predicting the incrementally added noise $\boldsymbol{\epsilon}$:
\begin{equation}
\mathcal{L}_{simple} = \mathbb{E}_{t, \mathbf{x}_0, \boldsymbol{\epsilon}}[\|\boldsymbol{\epsilon} - \boldsymbol{\epsilon}_\theta(\mathbf{x}_t, t)\|^2]
\end{equation}
For context-conditioned financial generation, TimeGrad \citep{rasul2021timegrad} integrates an RNN-based encoder with a score-based diffusion decoder, generating future states via Langevin dynamics where the context encoding $\mathbf{c}$ steers the reverse sampling:
\begin{equation}
\mathbf{x}_{t-1} = \frac{1}{\sqrt{\alpha_t}} \left( \mathbf{x}_t - \frac{\beta_t}{\sqrt{1 - \bar{\alpha}_t}} \boldsymbol{\epsilon}_\theta(\mathbf{x}_t, t, \mathbf{c}) \right) + \sigma_t \mathbf{z}
\end{equation}
Addressing the limitations of recurrent architectures in capturing extended dependencies, TimeDiT~\citep{cao2024timedit} replaces the RNN with a diffusion Transformer of the type introduced by Peebles and Xie~\citep{peebles2023scalable}. Utilizing patch embeddings and multi-head attention, TimeDiT operates on a $\mu$-parameterized loss function, explicitly aligning the predicted mean of the reverse process with its theoretical target:
\begin{equation}
\mathcal{L} = \sum_{t=1}^T \mathbb{E}_{q(\mathbf{x}_t^{tar}|\mathbf{x}_0^{con})} \left[ \|\boldsymbol{\mu}(\mathbf{x}_t^{tar}, \mathbf{x}_0^{con}) - \boldsymbol{\mu}_\theta(\mathbf{x}_t^{tar}, t|\mathbf{x}_0^{con})\|^2 \right]
\end{equation}
An alternative diffusion formulation leverages continuous-time score matching~\citep{song2019generative,song2021score}, optimizing a score network to approximate the gradient of the log-density:
\begin{equation}
\mathcal{L}_{score} = \mathbb{E}_{t, \mathbf{x}_0, \boldsymbol{\epsilon}} \left[ \left\| \boldsymbol{\epsilon} - \sigma_t \nabla_{\mathbf{x}_t} \log p_\theta(\mathbf{x}_t) \right\|^2 \right]
\end{equation}
While diffusion and score-based models generate high-fidelity distributions with sharp multi-modal properties, their iterative sampling procedures introduce significant inference latency, presenting an ongoing challenge for high-frequency financial applications.

\subsection{Time-Series Foundation Models}

Inspired by the success of Transformers~\citep{vaswani2017attention} and large language models~\citep{brown2020language} in natural language processing, current research is heavily invested in adapting the "pre-train, then fine-tune" paradigm to financial time-series extrapolation. These foundation models are trained on massive, heterogeneous datasets to derive generalized temporal representations, effectively enabling zero-shot inference and cross-domain adaptation. The primary challenge in this domain is bridging the continuous numerical space of financial data with the discrete, tokenized vocabulary natively processed by Transformer-based language models. Tokenization-based fine-tuning strategies directly address this by casting forecasting as a next-token prediction task. For instance, Chronos \citep{ansari2024chronos} scales time-series observations and maps them into a fixed dictionary of tokens using quantile binning:
\begin{equation}
\text{token}(\mathbf{x}) = \arg\min_i |x - q_i|
\end{equation}
where $q_i$ represent pre-computed quantiles. While this approach benefits from robust zero-shot generalization, the inherent discretization process sacrifices fine-grained numerical precision. Conversely, patch-based fine-tuning techniques, as exemplified by OneFitsAll \citep{zhou2023onefitsall}, bypass discretization by segmenting the time-series into sequences of sub-series patches. Each patch is projected into the high-dimensional embedding space of the LLM via a linear transformation:
\begin{equation}
\mathbf{E}_{patch} = \mathbf{W}_p \mathbf{x}_{patch} + \mathbf{b}_p
\end{equation}
These continuous patch embeddings are then prepended as visual-like tokens, preserving numerical fidelity while leveraging the LLM's cross-patch attention mechanisms.

\begin{figure}[t]
\centering
\resizebox{\textwidth}{!}{\input{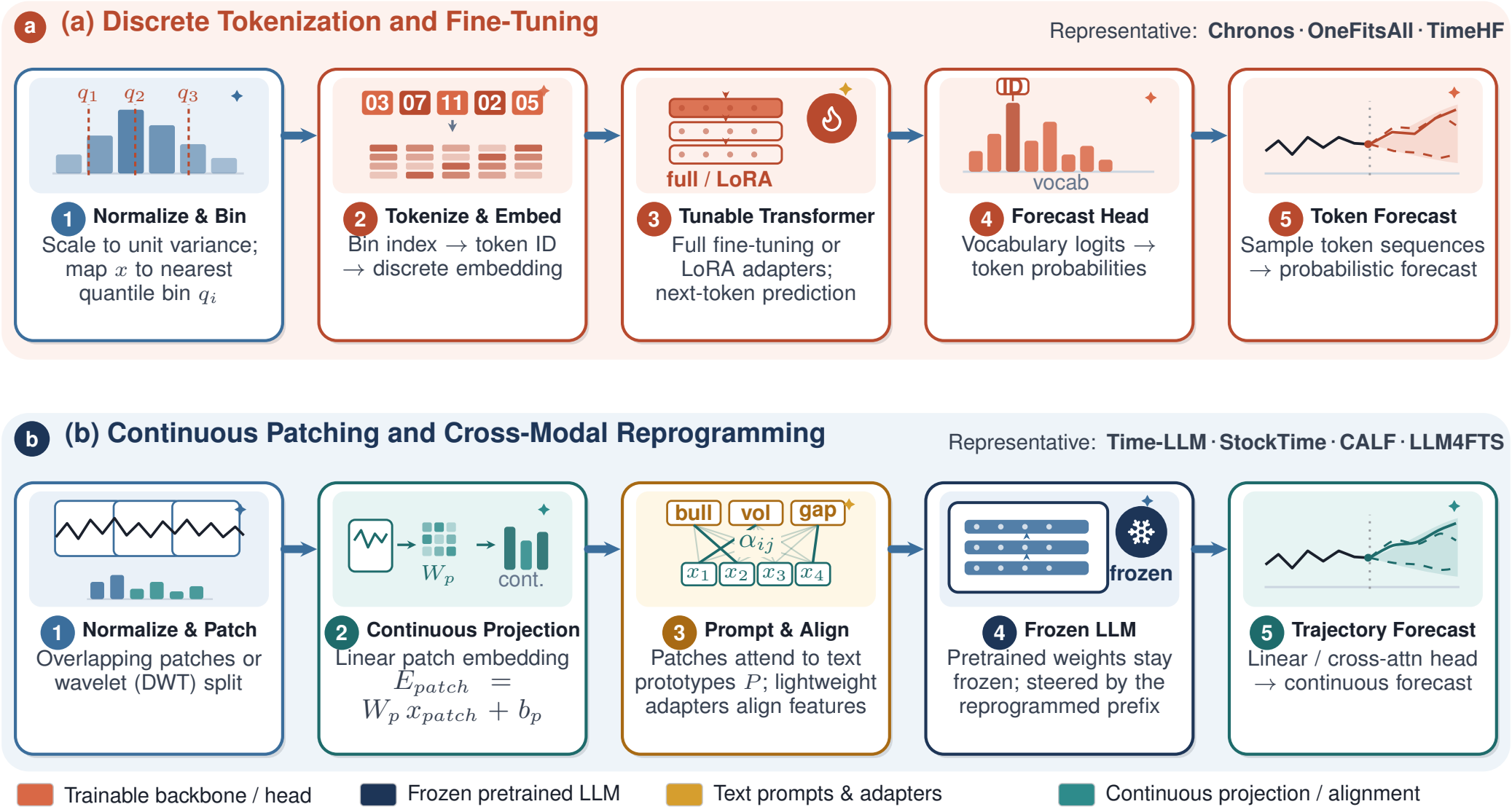}}
\caption{\textbf{Architectural paradigms for adapting foundation models and LLMs to financial time series.} \textbf{(a) Discrete tokenization and fine-tuning:} normalized numerical series are discretized via quantile binning into token sequences and passed through a tunable (full or LoRA) Transformer backbone. \textbf{(b) Continuous patching and cross-modal reprogramming:} normalized series are segmented via patching or wavelet transforms (DWT) and aligned via textual prompts, lightweight adapters, and continuous projection bridges to steer a frozen pretrained backbone.}
\label{fig:llm_comparison}
\end{figure}

As illustrated in Figure \ref{fig:llm_comparison}, beyond conventional fine-tuning, sophisticated model editing and reprogramming approaches have emerged to align disparate modalities using lightweight adapters, averting the computational burden of full-parameter updates. StockTime \citep{wang2024stocktime} enriches time-series representations by encoding high-frequency tick data alongside handcrafted textual summaries (e.g., "bullish engulfing pattern") via a dual-encoder. Similarly, frameworks like LLM4FTS \citep{liu2025llm4fts} and LLM-PS \citep{tang2025llmps} use dynamic time warping (DTW)~\citep{sakoe1978dynamic} and text-translation modules to bridge the semantic divide between raw price trajectories and natural language descriptions. A more fundamental alignment is achieved through Prompt-as-Prefix reprogramming, popularized by Time-LLM \citep{jin2024timellm}. This technique steers frozen LLMs by projecting time-series patches onto a set of learned "text prototypes" $\mathbf{P} \in \mathbb{R}^{M \times d}$ using cross-attention dynamics:
\begin{align}
\alpha_{ij} &= \text{softmax} \left(\frac{(\mathbf{W}_q \mathbf{x}_i) \cdot (\mathbf{W}_k \mathbf{p}_j)^\top}{\sqrt{d}}\right) \\
\tilde{\mathbf{x}}_i &= \sum_j \alpha_{ij} \mathbf{p}_j
\end{align}
The resulting reprogrammed patches act as informative prefixes for the frozen language model. Expanding upon this, the CALF architecture \citep{liu2025calf} employs a dual-branch structure with consistency losses to penalize the discrepancy between textual and temporal feature distributions.

In parallel, researchers are developing purpose-built forecasting architectures that integrate domain-specific inductive biases directly into the foundation model backbone. TimeHF \citep{qi2025timehf} introduces a time-series policy optimization (TSPO) framework that aligns generative outputs with specific financial human preferences, such as maximizing risk-adjusted returns, using reinforcement learning from human feedback (RLHF)~\citep{christiano2017deep,ouyang2022training}:
\begin{equation}
\mathcal{L}_{TSPO} = -\mathbb{E}_{\tau \sim \pi_\theta}[R(\tau)] + \beta \text{KL}[\pi_\theta \| \pi_{ref}]
\end{equation}
where $\pi_\theta$ denotes the policy (generative model) parameterized by $\theta$, $\tau \sim \pi_\theta$ is a sampled generation trajectory, $R(\tau)$ is the reward function that scores trajectory quality according to human financial preferences, $\beta$ controls the strength of the KL-divergence regularization, and $\pi_{\text{ref}}$ is the frozen reference policy that prevents catastrophic drift from pre-trained behavior.
FinCast \citep{zhu2025fincast} addresses the multi-scale nature of market data using a sparse mixture-of-experts (MoE) backbone~\citep{shazeer2017outrageously,fedus2022switch} enhanced with learnable frequency embeddings. To ensure the model delivers both accurate point estimates and reliable probabilistic bounds, it optimizes a joint Point-Quantile loss:
\begin{align}
\mathcal{L}_{PQ} &= \lambda_1 \mathcal{L}_{point} + \lambda_2 \mathcal{L}_{quantile} \\
\mathcal{L}_{quantile} &= \sum_q \rho_q(y - \hat{y}_q), \quad \rho_q(u) = u(q - \mathbb{I}(u < 0))
\end{align}
where $\mathcal{L}_{point}$ handles deterministic accuracy and the pinball loss derived from quantile regression~\citep{koenker1978regression} governs risk coverage, with the reported aim of improving robust zero-shot performance across asset classes.

\subsection{Emerging Trends}
Several bottlenecks remain before generative extrapolation models can be operationalized in live financial systems:
\begin{itemize}
    \item \textbf{Low-latency hybrid architectures:} Combining the fast inference of discriminative models with the distributional robustness of diffusion frameworks, potentially via knowledge distillation~\citep{hinton2015distilling}.
    \item \textbf{Utility-aligned evaluation:} Augmenting probabilistic scoring rules such as CRPS with financial utility metrics---including the Sharpe ratio~\citep{sharpe1994sharpe} and maximum drawdown---to better reflect trading objectives.
    \item \textbf{Causal microstructure constraints:} Incorporating structural market constraints~\citep{ohara1995market,gould2013limit} to eliminate look-ahead bias in synthetic market rollouts.
    \item \textbf{Efficient regime adaptation:} Developing lightweight fine-tuning protocols so large foundation models can adapt rapidly to structural regime shifts without catastrophic forgetting~\citep{mccloskey1989catastrophic,zenke2017continual}.
\end{itemize}

\subsection{Research Synthesis}
The progressive evolution of financial time-series extrapolation models demonstrates a clear overarching trajectory in machine learning: transitioning from deterministic, discriminative point predictors to expressive generative distribution learners, and ultimately culminating in large-scale foundation models. As synthesized in Table \ref{tab:extrapolation_comparison}, each methodological paradigm presents distinct trade-offs between inferential speed, distributional fidelity, and generalization capability. Classical and hybrid predictive models, such as ARIMA and LSTM-based architectures, remain attractive in latency-sensitive environments like high-frequency execution algorithms, where rapid point forecasting is important. However, their structural inability to quantify tail-risk and multimodal uncertainty limits their utility in comprehensive risk management. To resolve this, generative architectures—notably GANs and diffusion models—are often used in scenario generation and stress testing by synthesizing plausible multi-modal market trajectories. Studies of TimeGrad, TimeDiT, and related financial diffusion models often report better calibrated distributions than selected GAN baselines~\citep{rasul2021timegrad,cao2024timedit,tanaka2025cofindiff}, although this gain typically comes at the cost of substantially higher computational burden during iterative reverse-sampling. Time-series foundation models have recently become an important direction by exhibiting strong zero-shot forecasting capabilities in benchmark experiments, enabling the deployment of predictive systems across previously unseen assets or shifting market regimes. Despite this progress, foundation models still face with persistent challenges regarding temporal alignment, cross-modal semantic gaps, and the propensity to hallucinate implausible financial patterns over extended horizons.

\begin{table}[t]
\centering
\scriptsize
\caption{Comprehensive Comparison of Financial Time-Series Extrapolation Paradigms}
\label{tab:extrapolation_comparison}
\renewcommand{\arraystretch}{1.3}
\resizebox{\textwidth}{!}{
\begin{tabular}{lp{3.5cm}p{4cm}p{4.5cm}p{4cm}}
\toprule
\textbf{Paradigm} & \textbf{Output Format} & \textbf{Key Strengths} & \textbf{Primary Limitations} & \textbf{Typical Financial Use Cases} \\
\midrule
\textbf{Predictive Models} & Deterministic point forecasts & Extremely fast inference; highly interpretable methodologies. & Lacks robust uncertainty quantification; fails to model tail risks. & High-frequency trading; algorithmic order execution. \\
\textbf{GANs} & Sampled stochastic trajectories & Produces sharp, multi-modal sequences without iterative sampling. & Prone to severe training instability and mode collapse. & Scenario generation; counterfactual stress testing. \\
\textbf{Diffusion Models} & Sampled stochastic trajectories & Achieves strong distributional fidelity and stable convergence. & Iterative sampling process induces prohibitive computational latency. & Risk management; complex portfolio optimization. \\
\textbf{Foundation Models} & Zero-shot probabilistic forecasts & Exhibits promising cross-domain generalization and rapid adaptability. & Suffers from potential hallucination and difficult text-series data alignment. & Dynamic asset allocation; broad market backtesting. \\
\bottomrule
\end{tabular}
}
\end{table}

\section{Financial Time-Series Imputation}
\label{sec:imputation}

\subsection{Problem Formulation and Characteristics}
\label{sec:imputation_overview}

Financial time-series imputation is fundamentally formulated as a bidirectional, closed-format generation task. Given a multivariate sequence $\mathbf{X} \in \mathbb{R}^{T \times d}$ and a corresponding binary indicator mask $\mathbf{M} \in \{0, 1\}^{T \times d}$ where $m_{t,i} = 1$ denotes a missing value, the objective is to learn a conditional distribution $p(\mathbf{X}_{miss} | \mathbf{X}_{obs}; \theta)$ to accurately reconstruct the missing elements $\mathbf{X}_{miss} = \mathbf{X} \odot \mathbf{M}$ conditioned strictly on the observed elements $\mathbf{X}_{obs} = \mathbf{X} \odot (\mathbf{1} - \mathbf{M})$.

In financial contexts, the missingness mechanisms—missing completely at random (MCAR), missing at random (MAR), and missing not at random (MNAR), formalized by Rubin~\citep{rubin1976inference}—present unique challenges. MNAR is particularly prevalent due to structural market events such as sudden trading halts during market crashes or asynchronous trading hours across global exchanges, a setting related to non-synchronous observation of multivariate financial processes~\citep{hayashi2005covariance}. Consequently, imputation models must conquer two primary domain-specific hurdles. First, models must manage \textit{contiguous missingness}, where extended data outages corrupt long temporal windows. Second, models must maintain strict \textit{cross-variable consistency} without introducing look-ahead bias, which is critical to ensure that historical backtests of trading strategies remain structurally valid.

\subsection{Statistical, Interpolation, and Machine-Learning Baselines}

Early methodologies treated financial imputation primarily as a matrix-completion~\citep{candes2009exact} or interpolation problem rooted in explicit statistical assumptions. The classic Chow-Lin method \citep{chow1971} remains a foundational statistical approach for temporal disaggregation, frequently integrated with LASSO regression~\citep{tibshirani1996regression} to estimate high-frequency (e.g., monthly) values from low-frequency (e.g., quarterly) observations using auxiliary market indicators. Later, machine-learning techniques such as $k$-nearest-neighbour imputation~\citep{troyanskaya2001missing}, multiple imputation by chained equations (MICE)~\citep{vanbuuren1999multiple}, and Random Forests~\citep{breiman2001random}, including missForest~\citep{stekhoven2012}, offered flexible, non-parametric alternatives for tabular data imputation. The heterogeneous-data adversarial learning network proposed for FinTech applications by Khuwaja et al. \citep{NDDP} is included here as a related data-driven baseline. Operating in a continuous functional space, Kernel ridge regression~\citep{saunders1998dual,aronszajn1950theory}, in a fixed-income application~\citep{smith2020}, estimates missing discount curves by projecting noisy bond prices into a reproducing kernel Hilbert space (RKHS). This framework minimizes a weighted least-squares objective regularized with exponential weighting to deliberately suppress wild extrapolations during periods of high volatility.

As datasets expanded, traditional machine learning models such as $k$-nearest neighbours~\citep{troyanskaya2001missing}, MICE~\citep{vanbuuren1999multiple}, and Random Forest/missForest imputation~\citep{breiman2001random,stekhoven2012} were widely adopted. Random Forest imputation, in particular, leverages ensemble decision trees to dynamically predict missing values by capturing complex, non-linear feature interactions. Evidence from corporate-distress prediction indicates that tree-based ensembles can remain competitive with, and in some sparse-data settings outperform, deep learners~\citep{sideras2024bankruptcy}; the precise magnitude of the advantage is dataset-dependent.

\subsection{Tensor Factorization and Deep Sequential Approaches}

To accommodate higher-dimensional non-linearities and multivariate temporal dependencies, research progressed toward deep interpolation and tensor decomposition networks. Deep sequential fusion architectures, such as the BiGRU-BiLSTM framework proposed by Wang et al.~\citep{wang2021bigru}, capture bidirectional temporal flows using gated recurrent units~\citep{cho2014learning} within a bidirectional recurrent architecture~\citep{schuster1997bidirectional}, and employ a group method of data handling (GMDH) polynomial decoder~\citep{ivakhnenko1971polynomial} to reconstruct complex missing patterns in multivariate series.

Concurrently, tensor factorization models emerged as highly efficient solutions for structural missingness. NMTucker~\citep{varolgunes2023nmtucker}, building on Tucker decomposition~\citep{tucker1966some}, introduced a non-linear Matryoshka Tucker decomposition, systematically replacing linear core operations with neural network-based reconstructions and enforcing recursive core constraints to mitigate overfitting on sparse financial tensors. Expanding upon this, RegTensor \citep{zhou2023regtensor} facilitates fast, non-linear coupled tensor completion across multiple sparse datasets. By sharing factor matrices across tensors, it captures latent cross-market dynamics while strictly enforcing uncorrelated temporal embeddings via an orthogonal regularization penalty:
\begin{equation}
\mathcal{L}_{RegTensor} = \mathcal{L}_{recon} + \lambda \|\mathbf{U}^\top \mathbf{U} - \mathbf{I}\|_F^2
\end{equation}
where $\mathbf{U}$ represents the temporal factor matrix and $\lambda$ controls the orthogonal constraint. While computationally efficient, these models occasionally fail to capture the high-frequency volatility jumps inherent to tick-level financial data.

\subsection{Adversarial and Generative Imputation Dynamics}

To overcome the smoothing effects typical of standard interpolators, Generative adversarial networks (GANs)~\citep{goodfellow2014gan,yoon2018gain} formulate missing data recovery as a competitive game. However, standard GANs frequently suffer from severe distributional incoherence—commonly referred to as "drift"—during contiguous data outages. To directly address this, AttnWGAIN \citep{wang2025attn} substitutes traditional convolutional layers with diagonal masked attention blocks, explicitly forcing the generator to jointly learn temporal and feature-wise correlations without accessing masked future tokens. Similarly, ImputeGAN~\citep{qin2023imputegan} leverages an Informer-based generator~\citep{zhou2021informer} utilizing probabilistic sparse attention, significantly reducing the $O(L^2)$ computational complexity of long-sequence dependencies while maintaining fidelity.

To rigorously enforce distributional stability across extensive missing windows, the CWGAIN-GP framework \citep{wang2024cwgain} employs a conditional Wasserstein GAN fortified with a gradient penalty~\citep{arjovsky2017wgan,gulrajani2017wgangp}. By conditioning the adversarial game on the observation mask $\mathbf{M}$ and enforcing Lipschitz continuity, it successfully bounds the generative drift, ensuring that the synthetic interpolations mathematically align with the heavy-tailed distributions of surrounding observable financial regimes.

\subsection{Diffusion and Foundation Models for Missing Data}

Score-based diffusion models~\citep{ho2020ddpm,song2019generative,song2021score} have become a leading approach for probabilistic imputation by treating missing value reconstruction as a conditional generative process. These architectures define a forward process that adds Gaussian noise strictly to the missing regions (or the entire sequence, masked subsequently), and optimize a reverse denoising step conditioned on $\mathbf{X}_{obs}$:
\begin{equation}
\mathcal{L}_{diff} = \mathbb{E}_{\mathbf{x}_0, \boldsymbol{\epsilon}, t}[\|\boldsymbol{\epsilon} - \boldsymbol{\epsilon}_\theta(\mathbf{x}_t, t, \mathbf{X}_{obs})\|^2]
\end{equation}
A central architecture in this domain is CSDI \citep{tashiro2021csdi}, which utilizes a dual 2D-attention mechanism to seamlessly integrate temporal dynamics and cross-feature correlations. Subsequent works such as LSSDM, Score-CDM, and SaSDim \citep{LSSDM, Score-CDM, SaSDim} further advanced this paradigm. To eliminate the "boundary disharmony" problem—unrealistic volatility jumps at the borders of observed and imputed regions—advanced diffusion models incorporate explicit consistency constraints across temporal and spatial horizons \citep{zhang2024spatial}, as well as cross-variable boundaries \citep{zhou2024cross}.

Furthermore, models like LSCD \citep{fons2025lscd} and SPDM \citep{SPDM} employ frequency-domain transformations to map 1D time series into 2D periodic representations. This isolates stable macroeconomic cyclical components from high-frequency market microstructure noise during the denoising phase. Expanding this to transformer scales, TimeDiT \citep{cao2024timedit} introduces a diffusion Transformer (DiT)~\citep{peebles2023scalable} utilizing a unified masking strategy, uniquely enabling fine-tuning-free model editing. This allows quantitative analysts to directly inject external physical constraints or market heuristics into the sampling trajectory.

Simultaneously, large language models (LLMs), building on few-shot language-model capabilities~\citep{brown2020language}, have been adapted for heterogeneous tabular and sequential data imputation. LLM-Forest \citep{chen2023llmforest} pioneers an ensemble approach utilizing graph-augmented prompts. It constructs bipartite graphs to map data entries to feature values, utilizing hierarchical merging to retrieve nearest neighbors. These neighbors serve as few-shot prompts for a forest of LLMs, resolving the final imputed value via confidence-weighted voting. Additionally, frameworks like MTabGen \citep{liu2023mtabgen} bridge diffusion dynamics and mixed-type tabular formats by running parallel forward processes for categorical and continuous numerical features, unifying them via columnar embeddings.

\subsection{Emerging Trends}

Recent literature indicates a substantial shift toward handling complex, non-random missing patterns through specialized extensions of these generative frameworks. As documented in recent methodological surveys by Shan et al.~\citep{shan2021} and Du et al.~\citep{du2024}, the field is rapidly moving away from isolated point-interpolators toward unified, context-aware sequence modelers. We highlight three critical emerging trends driving this evolution:
\begin{enumerate}
    \item \textbf{Unified Multi-Task Architectures.} Instead of treating imputation as an isolated preprocessing step, modern models jointly solve related financial tasks to strengthen representation learning. Miao et al.~\citep{miao2025} propose coupled diffusion models performing joint forecasting and imputation; Zhang et al.~\citep{zhang2023imputation} employ dual-attention networks for local and global dependencies; Cai et al.~\citep{cai2025} use temporal graph networks (TGNs)~\citep{rossi2020temporal} to model cross-asset spillovers during fragmented outages~\citep{chen2023b}; and Zhang et al.~\citep{zhang2025a} integrate textual sentiment into multi-modal price imputation.
    \item \textbf{High-Frequency and Microstructure Imputation.} Standard daily-level imputers often fail on Limit Order Book (LOB) data. Bamford et al.~\citep{bamford2023} and Shankar et al.~\citep{shankar2025} introduce specialized architectures and benchmarks respecting LOB queue dynamics and volume imbalances, while Nater and Khayati~\citep{nater2025} propose scalable probabilistic imputation bypassing iterative diffusion latency for HFT settings.
    \item \textbf{Regime-Awareness and Stress-Testing Protocols.} Because structural breaks often coincide with missing data (e.g., trading halts), Qian et al.~\citep{qian2024} and Gao et al.~\citep{gao2024} introduce dynamic regime-aware score-based models. In parallel, Wi et al.~\citep{wi2023} advocate \textit{stratified stress-testing evaluation} during simulated crashes, while Wang et al.~\citep{wang2024c} establish strict cross-validation guidelines to prevent look-ahead leakage in deep imputers.
\end{enumerate}

\subsection{Research Synthesis}

The landscape of financial missing data recovery is defined by a rigorous trade-off between computational efficiency and generative fidelity, as synthesized in Table~\ref{tab:imputation_comparison}. The empirical case for diffusion-based imputation is, however, less settled than the tabular taxonomy above might suggest. The most-cited diffusion imputer, CSDI~\citep{tashiro2021csdi}, reports a 40--65\% improvement over probabilistic baselines and a 5--20\% improvement over deterministic baselines---but on \emph{healthcare and environmental} datasets, not financial. Direct head-to-head benchmarks that put diffusion imputers (CSDI, TimeDiT, LSCD) on the same financial dataset as GAN imputers (GAIN, AttnWGAIN, ImputeGAN, CWGAIN-GP) are not standard in the literature, and the few within-paper comparisons that exist (e.g.\ Score-CDM vs GAIN on air-quality or electricity data) do not transfer cleanly to the financial regime of contiguous missingness and regime-switching volatility. The honest reading is therefore: diffusion models are the most promising current direction for high-fidelity imputation under contiguous missingness, but the claim that they ``stand unrivaled'' for financial imputation specifically rests on architectural plausibility and on transferred evidence rather than on a published financial benchmark. Tensor factorization and tree-based methods remain preferable when the constraint is large-scale historical-database throughput rather than peak reconstruction quality.

\begin{table}[t]
\centering
\scriptsize
\caption{Comparative Analysis of Financial Time-Series Imputation Frameworks}
\label{tab:imputation_comparison}
\renewcommand{\arraystretch}{1.3}
\resizebox{\textwidth}{!}{
\begin{tabular}{lp{3.5cm}p{4cm}p{4.5cm}}
\toprule
\textbf{Methodology} & \textbf{Core Mechanism} & \textbf{Key Advantages} & \textbf{Primary Limitations} \\
\midrule
\textbf{Matrix/Tensor Completion} & Low-rank factorization & Highly computationally efficient; effective on sparse data. & Fails to capture non-linear volatility clustering. \\
\textbf{Tree-Based (Random Forest)} & Non-linear ensemble regression & Extremely robust to high missing rates (e.g., 50\%+). & Struggles with high-frequency temporal dependencies. \\
\textbf{GAN-Based Models} & Adversarial distribution matching & Sharp interpolations; mitigates drift via gradient penalties. & Mode collapse; unstable training on extreme outages. \\
\textbf{Diffusion Models} & Conditional reverse denoising & State-of-the-art fidelity; preserves cross-asset correlations. & High inference latency prohibitive for real-time systems. \\
\textbf{LLM/Graph Frameworks} & Bipartite graphs \& textual prompting & Excels on mixed-type (categorical/numerical) tabular data. & Heavy computational footprint; context-window limits. \\
\bottomrule
\end{tabular}
}
\end{table}

\section{Financial Time-Series Synthesis}
\label{sec:synthesis}

\subsection{Problem Formulation and Characteristics}
\label{sec:synthesis_overview}

Financial Time-Series Synthesis (FTSS) refers to the systematic, algorithmic generation of statistically credible and temporally coherent synthetic sequences. The overarching objective is to enlarge or enrich the empirical sample space upon which downstream quantitative models and trading agents are trained. Unlike extrapolation (which predicts the continuation of a partial series) or imputation (which mathematically restores broken or missing intervals), FTSS is designed to create entirely new, unobserved data manifolds from scratch. Formally, the goal is to learn a generative model $p_\theta(\mathbf{X})$ that closely approximates the true multidimensional data-generating distribution $p_{data}(\mathbf{X})$, enabling unconditional or condition-guided sampling of synthetic market trajectories $\hat{\mathbf{X}}$.

\begin{figure}[t]
\centering
\resizebox{\textwidth}{!}{\input{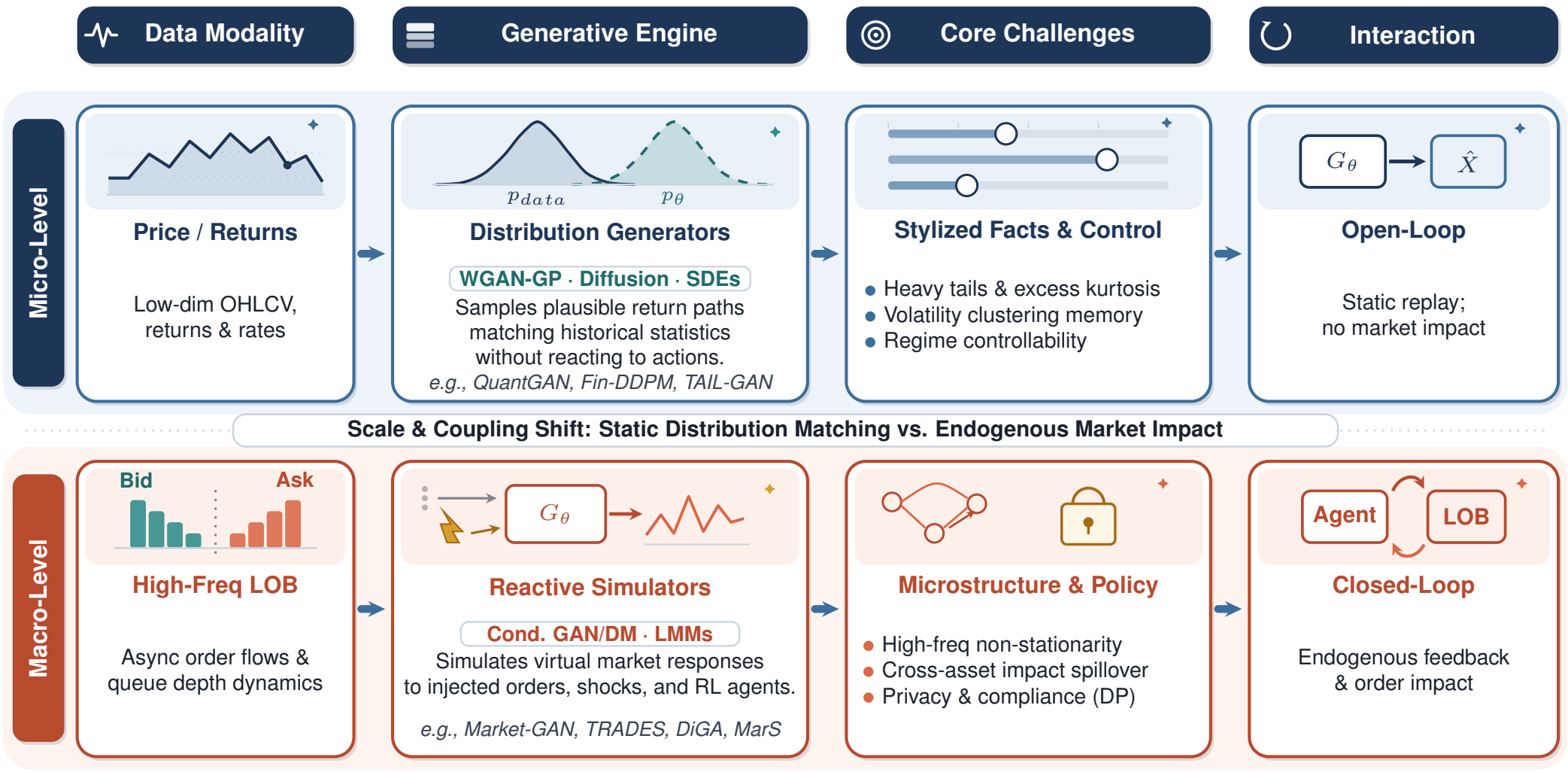}}
\caption{\textbf{Multi-scale architectural comparison of financial time-series synthesis.} \textbf{Micro-level synthesis (top)} generates univariate or low-dimensional asset price and return trajectories via distribution-matching models (WGAN-GP, TCN, score diffusion, SDEs) in an open-loop, non-interactive setting focused on stylized-fact fidelity. \textbf{Macro-level simulation (bottom)} models high-frequency limit order books (LOBs) and asynchronous order flows via conditional generative models and large market models in a closed-loop, interactive setting supporting endogenous market impact and counterfactual shocks.}
\label{fig:ftss_comparison}
\end{figure}

The primary functions of FTSS include restoring population heterogeneity, rebalancing extremely heavy-tailed historical episodes to correct dataset skewness, and providing controlled, counterfactual market regimes for rigorous stress testing. As shown in Figure \ref{fig:ftss_comparison}, methodologically, the literature can be categorized across two distinct scales: \textit{micro-level synthesis}, which focuses on generating univariate or low-dimensional asset prices and return sequences, and \textit{macro-level market simulation}, which attempts to reproduce complex, asynchronous market microstructures~\citep{ohara1995market,gould2013limit} such as order flows and full limit order books (LOB).

\subsection{Micro-Level Asset Returns and Pricing Dynamics}

Micro-level synthesis targets the generation of asset price trajectories and return sequences, serving primarily as a sophisticated data augmentation mechanism. Early applications of generative adversarial networks (GANs)~\citep{goodfellow2014gan} in this domain frequently suffered from severe training instability and mode collapse, largely due to the financial stylized facts~\citep{cont2001empirical,mandelbrot1963variation}, such as pronounced volatility clustering and non-Gaussian heavy tails.

To overcome these barriers, the field rapidly transitioned to Wasserstein GANs (WGANs)~\citep{arjovsky2017wgan,naritomi2020data}, which replace the structurally unstable Jensen-Shannon divergence with the Wasserstein-1 (Earth Mover's) distance. The optimization objective focuses on minimizing:
\begin{equation}
W_1(\mathbb{P}_r, \mathbb{P}_g) = \inf_{\gamma \in \Pi(\mathbb{P}_r, \mathbb{P}_g)} \mathbb{E}_{(\mathbf{x}, \tilde{\mathbf{x}}) \sim \gamma}[\|\mathbf{x} - \tilde{\mathbf{x}}\|]
\end{equation}
where $\Pi(\mathbb{P}_r, \mathbb{P}_g)$ denotes the set of all joint distributions mapping the real distribution $\mathbb{P}_r$ to the generated distribution $\mathbb{P}_g$. The WGAN family was extended for finance in five methodologically distinct directions:
\begin{itemize}
    \item \textbf{QuantGAN}~\citep{wiese2020} established the WGAN+temporal convolutional network (TCN)~\citep{bai2018empirical} template for multi-step unconditional price-path generation. Its verification protocol relies on reproducing eight classical stylized facts (leverage, volatility clustering, heavy tails, absence of autocorrelation in returns, long-memory in absolute returns, etc.) on synthetic S\&P~500 paths; the same study reports that QuantGAN-generated trajectories pass all eight checks while the baseline convolutional GAN fails on at least three. QuantGAN is, however, restricted to \emph{univariate} return series---a limitation that every constraint-aware variant below explicitly tries to relax.
    \item \textbf{RSQGAN}~\citep{RSQGAN} injects \emph{regime awareness} into the generator by conditioning on a latent regime variable (typically inferred via a hidden Markov model~\citep{rabiner1989tutorial,hamilton1989new} over historical returns). The reported value proposition is distributional alignment \emph{across} regimes rather than within a single regime: paths sampled under the bull regime should resemble bull-period historical paths, and likewise for bear and transition periods. The conditioning mechanism is comparatively cheap (a single discrete regime index appended to the noise input) and is the only one of the four that does not require a custom loss function.
    \item \textbf{DAT-CGAN}~\citep{DAT-CGAN} reformulates the GAN objective around \emph{decision-related} quantities rather than marginal distributions. Concretely, the discriminator is trained against a multi-Wasserstein loss evaluated on portfolio-level statistics (e.g.\ cumulative PnL, Sharpe ratio~\citep{sharpe1994sharpe}, drawdown) computed on rolling windows of the generated path. The authors demonstrate on a multi-time-step portfolio-choice task that DAT-CGAN improves generative quality on both the underlying data and on decision-related quantities relative to strong GAN baselines. The cost is a loss function that is harder to optimize: training stability degrades when the decision-statistic set grows.
    \item \textbf{Jinkou}~\citep{Jinkou} imposes \emph{state-variable constraints} that keep generated trajectories consistent with economically meaningful drivers (e.g.\ macro factors, implied volatility surfaces). Unlike the other three, Jinkou is positioned for scenario generation rather than return-path generation, which makes it a natural bridge from micro-level synthesis to macro-level market simulation.
    \item \textbf{TAIL-GAN}~\citep{cont2025tailgan} stands apart from the other three because its training criterion is not a divergence over the data distribution at all but a \emph{risk-functional score} based on the joint elicitability of Value-at-Risk (VaR) and Expected Shortfall (ES)~\citep{acerbi2002coherence,acerbi2014expected}. The discriminator is optimized against the Acerbi--Szekely scoring function~\citep{acerbi2014expected}, which is the standard backtesting score for VaR/ES; the generator therefore receives gradient signal dominated by tail outcomes rather than by typical samples. This matters because, as Cont et al.~\citep{cont2025tailgan} argue explicitly, Wasserstein- or cross-entropy-based losses are sample-dominated and structurally fail to capture tail events---which is exactly the regime regulators care about. Their empirical evaluation compares Tail-GAN against a Historical Simulation baseline and a plain WGAN on a five-name universe (AAPL, AMZN, GOOG, JPM, QQQ) for the period 2019-11 to 2019-12. On out-of-sample VaR/ES estimation for static buy-and-hold, mean-reversion, and trend-following strategies, the reported OOS relative errors are: Historical Simulation $\sim$10.4\%, WGAN $\sim$26.9\%, Tail-GAN $\sim$10.1\%---i.e.\ Tail-GAN closes most of the gap to the oracle, while a vanilla WGAN does roughly 2.5$\times$ worse. On the more demanding score-based test of distributional fidelity under dynamic strategies, Tail-GAN achieves a 21.3\% rejection rate versus WGAN's 11.4\% and historical simulation's 0\%---the higher rejection rate being preferable, since it indicates the synthetic distribution is distinguishable from the test set in the way real markets are. Two limitations temper the result: (i) the headline numbers are on a one-month training window with five names, so scalability to a full S\&P~500 universe required eigenportfolio-based dimensionality reduction, with Tail-GAN(Eig) at 25.6\% OOS error versus Historical Simulation at 25.9\% (a much smaller gap); (ii) Tail-GAN does \emph{not} target stylized-fact reproduction---its evaluation is risk-functional only, so it is complementary to rather than substitutable for QuantGAN/RSQGAN.
\end{itemize}

Despite the improvements brought by WGANs, score-based diffusion models~\citep{song2019generative,song2021score} have been increasingly applied to multi-asset return synthesis with the explicit goal of preserving cross-sectional correlation matrices. The empirical case for this claim is, however, mostly \emph{within-paper} rather than cross-paper: CoFinDiff \citep{tanaka2025cofindiff}, Fin-DDPM \citep{takahashi2024generation}, and GBM-Diff \citep{kim2025gbm} each report better cross-correlation preservation against their own GAN baselines on their own chosen datasets, but a shared benchmark that pits all three against the same WGAN/QuantGAN family on the same multi-asset universe is not currently standard practice. The forward diffusion process systematically corrupts real financial data $\mathbf{x}_0$ over $T$ steps by adding Gaussian noise:
\begin{equation}
q(\mathbf{x}_t | \mathbf{x}_{t-1}) = \mathcal{N}(\mathbf{x}_t; \sqrt{1 - \beta_t}\mathbf{x}_{t-1}, \beta_t \mathbf{I})
\end{equation}
where $\beta_t$ dictates the variance schedule. A parameterized neural network $\theta$ then learns the reverse denoising process:
\begin{equation}
p_\theta(\mathbf{x}_{t-1} | \mathbf{x}_t) = \mathcal{N}(\mathbf{x}_{t-1}; \boldsymbol{\mu}_\theta(\mathbf{x}_t, t), \Sigma_\theta(\mathbf{x}_t, t))
\end{equation}
Score-matching techniques allow models such as Fin-DDPM and CoFinDiff \citep{takahashi2024generation, tanaka2025cofindiff} to seek improved distributional stability relative to selected GAN baselines, although comparisons remain largely within-paper. To impose domain-consistent dynamics, models such as GBM-Diff and Fin-Denoiser \citep{kim2025gbm, wang2024denoiser} structurally incorporate geometric Brownian motion (GBM) priors~\citep{black1973pricing} into diffusion stochastic differential equations (SDEs) to constrain baseline dynamics, although these priors do not by themselves guarantee financial validity.

\subsection{Macro-Level Market Simulation and Order Flows}

Macro-level simulation elevates the generative objective from simple price paths to the reproduction of complex market microstructures and multi-agent interactive environments. By generating realistic Limit Order Books (LOB) and order flows, these models facilitate the high-fidelity validation of execution strategies without exposing institutions to real capital risk.

Macro-level market simulation has progressed through three architectural generations, though a careful reading of the empirical evidence suggests that the strongest claims about the diffusion/LMM wave need qualification:
\begin{enumerate}
    \item \textbf{Conditional GANs for Correlated Price Paths.} Aimed at reproducing the cross-asset correlation structure that vanilla WGANs miss. Masi et al.~\citep{CoMeTS-GAN} explicitly model correlated stock-market time series by injecting a learnable correlation block into the generator, evaluated on the LOBSTER limit-order-book dataset. Istiaque et al.~\citep{istiaque2024cts} extend this idea to \emph{conditional} simulation, conditioning on macro state variables so that the generated regime matches a user-supplied label. Xia et al.~\citep{xia2024market} (Market-GAN) go further with a two-stage pipeline in which the first stage generates a market state and the second stage generates price paths conditioned on it. These three papers share a common limitation: their empirical evaluation is mostly on stylized-fact reproduction, and the downstream utility (i.e.\ ``does the synthetic data actually improve trading agents trained on it?'') is rarely reported. Kazadaev et al.~\citep{GAN-MoEx} report a momentum-effect-specific benchmark on Moscow Stock Exchange data and show that GAN-synthetic trajectories reproduce the observed momentum premium; this is one of the few macro-simulation papers with an economic downstream task as the headline metric.
    \item \textbf{Macroeconomic Conditioning.} Alex et al.~\citep{alex2024macroeconomic} (MacroSynth) directly condition on macroeconomic factor panels (CPI, rates, credit spreads) so that generated market scenarios are internally consistent with a specified macro state. The reported evaluation is downstream mean-variance and risk-parity allocations computed on synthetic samples, with the synthetic allocations showing sign-consistent risk premia relative to history. The methodological advance here is that the conditioning signal is itself an economic primitive, not a latent regime inferred from the data---a useful design choice for stress-testing use cases where the user specifies the macro scenario in advance.
    \item \textbf{Diffusion and Large Market Models.} The most recent wave of macro-simulation work has moved to diffusion and discrete-token foundation models. Berti et al.~\citep{berti2025trades} propose TRADES, a transformer-based denoising diffusion engine conditioned on market state for LOB order-flow simulation. The headline empirical claim is a 3.27- and 3.48-point improvement on the predictive score (MAE between real-data-trained and synthetic-data-trained price-prediction models) over the prior state of the art on two stocks. The authors themselves note that ``there is a notable absence of quantitative metrics for evaluating generative market simulation models in the literature''---the field has been inventing its own evaluation protocols, which makes between-paper comparison fragile. Huang et al.~\citep{huang2024diga} (DiGA / DigMA) split the problem into two stages: a conditional diffusion model over time-evolving distribution parameters of mid-price return rate and order arrival rate, and a meta-agent with financial economic priors that samples orders from the learned distributions. This decomposition sidesteps the difficulty of directly diffusing over discrete order sequences. Li et al.~\citep{li2025mars} (MarS) push the boundary furthest by training a Large Market Model (LMM)---a transformer foundation model over discrete order tokens, analogous to a language model over text---and report order-level interactive simulation that is responsive to user-injected orders.
\end{enumerate}

Two important caveats qualify the evidence for this third generation of diffusion and large-market-model approaches. First, all three diffusion/LMM papers report improvements over a small set of in-paper baselines, not over a shared benchmark, so the apparent dominance of diffusion over GANs in macro simulation is a within-paper claim rather than a cross-paper empirical fact. Second, the diffusion and LMM papers report evaluation on at most two stocks (TRADES) or single datasets (DiGA, MarS); whether the reported fidelity survives a regime change (e.g.\ 2008 crisis, 2020 COVID) is not established. The survey's earlier claim that ``macro-level LOB simulation and controllable text-to-market generation are still in their infancy'' is therefore better supported than the implicit ``diffusion vastly outperforms GANs'' reading: the field has demonstrably advanced methodologically (transformer denoising, LMM-style discrete tokenization, meta-agent decomposition), but the empirical case for production deployment remains open. We flag this as a measurement gap the field would benefit from closing.

\subsection{Privacy-Preserving and Regulation-Aware Generation}

The financial industry is heavily bottlenecked by strict data-sharing regulations (e.g., GDPR, CCPA). Synthetic data generation provides a mathematically viable pathway to share proprietary datasets across institutional boundaries without violating compliance standards. Models such as NVF-DPGAN \citep{NVF-DPGAN} directly incorporate differential privacy (DP) mechanisms~\citep{dwork2006differential,dwork2014algorithmic} into the generative training process. By clipping gradients and injecting calibrated noise during optimization, the framework provides a formal $(\epsilon,\delta)$-DP bound on membership inference~\citep{shokri2017membership}; this bound limits, but does not eliminate, inference about individual records or proprietary signals. The ongoing central research focus in this sub-domain is optimizing the delicate trade-off between strict privacy bounds ($\epsilon$) and the downstream predictive utility of the resulting synthetic series.

% \subsection{Advanced Conditional Generation and Emerging Trends}
\subsection{Emerging Trends}

Recent literature reflects a rapid maturation of financial synthesis, particularly transitioning away from unconditional generation toward highly controllable, context-aware frameworks. Rather than treating synthesis as a purely statistical exercise, recent models simultaneously condition on diverse metadata and partially observed signals to dictate the semantic direction of the synthetic output \citep{gholamrezaei2023conditioning}.

For instance, Lozano et al.~\citep{lozano2023dual} propose advanced dual-sourced diffusion networks that align text-based market sentiment directly with numerical trajectory generation, ensuring exceptionally high temporal coherence across modalities. Parallel to improvements in fidelity, there is a critical push to reduce the computational burden of generative sampling. Tao et al.~\citep{tao2024} introduce distillation techniques~\citep{hinton2015distilling} specifically designed to accelerate the generation process, a critical requirement for deploying synthetic simulators in live, high-frequency trading environments. Finally, Oppel et al.~\citep{oppel2025} demonstrate how these advanced conditional generators are practically utilized, embedding them into dynamic stress-testing pipelines to evaluate institutional portfolio resilience under highly specific, synthetically engineered counterfactual crises.

\subsection{Research Synthesis}

Data synthesis currently represents the most dynamic and rapidly evolving branch of Financial Time-Series Generation (FTSG). As summarized in Table \ref{tab:synthesis_comparison}, the field relies on a diverse array of generative architectures, each serving distinct institutional needs. While micro-level return generation has become comparatively well developed—reliably capturing volatility clustering and cross-asset correlations via diffusion models—macro-level LOB simulation and controllable text-to-market generation are still in their infancy. Moving forward, the transition towards computationally efficient, privacy-preserving, and condition-specific market simulators can lower barriers to algorithmic trading research and enhance the capability of financial institutions to conduct rigorous, counterfactual stress testing.

\begin{table}[t]
\centering
\scriptsize
\caption{Comparative Overview of Financial Time-Series Synthesis Paradigms}
\label{tab:synthesis_comparison}
\renewcommand{\arraystretch}{1.3}
\resizebox{\textwidth}{!}{
\begin{tabular}{lp{3.5cm}p{4cm}p{4.5cm}}
\toprule
\textbf{Model Paradigm} & \textbf{Core Methodology} & \textbf{Primary Strengths} & \textbf{Key Limitations} \\
\midrule
\textbf{Wasserstein GANs} & Adversarial minimax game with Earth Mover's distance & Rapid inference; highly effective for targeted metric alignment. & Susceptible to mode collapse; struggles with microstructural nuance. \\
\textbf{Diffusion \& SDEs} & Iterative forward noising and reverse score-matching & Exceptional distributional fidelity; easily integrates financial priors (e.g., GBM). & Computationally intensive sampling process limits real-time utility. \\
\textbf{Large Market Models} & Transformer-based discrete sequence modeling & Scales to asynchronous tick data; enables interactive agent simulation. & Requires massive computational infrastructure and vast order-flow datasets. \\
\textbf{DP-Generators} & Differentially private gradient clipping & Ensures strict regulatory compliance and data anonymization. & Incurs a harsh trade-off between privacy bounds ($\epsilon$) and data utility. \\
\bottomrule
\end{tabular}
}
\end{table}

\section{Financial Applications}
\label{sec:applications}

\subsection{Extrapolation and the Application Landscape}
\label{sec:applications_overview}
% ---------------------------------------------------------------------

This section zooms out to the downstream use-cases that actually justify an FTSG
model in a quantitative-finance workflow. We organize the discussion
along the task axis (FTSE, FTSI, FTSS) and end with a cross-cutting
paragraph on shared infrastructure (RL training gyms, risk-management
sandboxes, and synthetic-data sharing). Throughout, we restrict
ourselves to peer-reviewed or peer-reproducible works whose authors
explicitly evaluate against a real downstream application rather than
only on statistical fidelity.

% --- 5.3.1 Applications of FTSE -------------------------------------

FTSE is the most mature sub-task in deployment. The classical use-case
is to feed extrapolated point or quantile forecasts into a downstream
decision module, and the strongest evidence that this works comes from
the deep-reinforcement-learning (DRL) literature.
FinRL~\citep{liu2020finrl} and its successor
FinRL-Meta~\citep{liu2022finrlmeta} treat pretrained time-series
forecasters (LSTM, Transformer, or more recently LLM-based adapters) as
the observation pipeline for PPO/A2C/SAC trading agents~\citep{schulman2017proximal,mnih2016asynchronous,haarnoja2018soft} trained on
Dow-30 and S\&P-500 constituents; their empirical study reports that
agents whose observation encoders are first fine-tuned on FTSE targets
achieve higher Sharpe ratios~\citep{sharpe1994sharpe} and lower maximum drawdown than agents trained on
raw OHLCV. Hierarchical extensions such as
HRPM~\citep{wang2020hrpm} couple a portfolio-management FTSE head with
a separate order-execution head, explicitly accounting for price
slippage when large extrapolation errors are amplified by capital
allocation. Time-LLM~\citep{jin2024timellm} and CALF~\citep{liu2025calf} are representative financial forecasters with adapter architectures related to these workflows; direct, standardized FinRL comparisons remain limited.

A second, often-overlooked use of FTSE is volatility and risk
forecasting. TAIL-GAN~\citep{cont2025tailgan} is explicitly designed to
satisfy the joint elicitability of Value-at-Risk and Expected Shortfall,
and its authors plug the tail-respecting generator into a VaR back-test
to examine coverage under VaR/ES back-testing criteria~\citep{acerbi2014expected}. On the option-pricing side,
deep generative models of the underlying (e.g., quant GAN variants) have
been used to produce Monte-Carlo paths~\citep{boyle1977options} that replace historical
resampling for pricing exotic payoffs, where the FTSE tail behavior
dominates pricing error. FTSE outputs also feed
stochastic-portfolio-optimization engines: Hybrid CGAN for Portfolio
Analysis~\citep{lu2022hybrid} trains a conditional GAN whose label is
the Markowitz risk-aversion level~\citep{markowitz1952portfolio}, and the resulting synthetic future
paths are scored by an optimizer that selects weights without committing
to a single forecast.

% --- 5.3.2 Applications of FTSI -------------------------------------
\subsection{Imputation}

FTSI is most often deployed in production at the data-engineering
layer, where its outputs feed classical pipelines rather than a learning
agent. Yoon et al.~\citep{yoon2018gain} introduced GAIN, the generative-adversarial
imputation paradigm, and it remains a baseline in many open finance
datasets for handling missing quotes during off-hours, ticker
delistings, and exchange halts. Subsequent work has tightened the fit
between GAN imputation and financial time structure:
ImputeGAN~\citep{qin2023imputegan} and
AttnWGAIN~\citep{wang2025attn} replace generic CNN backbones with
Informer and diagonal-masked attention respectively, both reporting
smaller distributional drift on the K-line dataset than linear interpolation or MICE
 baselines~\citep{vanbuuren1999multiple}. Beyond price reconstruction, missing-data scenarios in
finance also arise at the macro layer.
FCI~\citep{herculano2025financial} uses Bayesian factor imputation to
keep Financial Condition Indices computable during incomplete-reporting
periods (e.g., during COVID-era reporting lags), demonstrating that
imputed macro factors can materially change the sign of the indicator
relative to linear interpolation.

A second family of applications concerns downstream classifier
performance on financial tabular data. For instance, Emaan~\citep{emaan2025improving} reports
that Transformer-enhanced GAN oversampling for synthesizing minority fraud transactions yields substantial gains
in detection recall compared to heuristic oversampling methods such as
SMOTE~\citep{chawla2002smote} on standard credit-card transaction benchmarks;
similarly, in credit-scoring ensembles~\citep{liu2021classification},
GAN-augmented minority classes materially reduce false-negative rates.
These studies reinforce that, in the financial setting, generative
imputation and augmentation are rarely the final product; rather, they
serve as value-adding pre-processing steps whose utility is judged by
downstream predictive metrics.

% --- 5.3.3 Applications of FTSS -------------------------------------
\subsection{Synthesis}

FTSS is the sub-task with the broadest and most consequential deployment
surface. We organize it along four core stages of the quantitative strategy lifecycle:
\begin{itemize}
    \item \textbf{Interactive Agent-Based Market Simulators:} ABIDES~\citep{byrd2019abides} and its Gym-compatible successor
ABIDES-Gym~\citep{amrouni2021abides} are agent-based discrete-event
simulators that wrap a synthetic limit-order-book generator in an
OpenAI Gym interface~\citep{brockman2016openai}, enabling head-to-head backtests of RL agents that
interact with thousands of background traders.
Balch et al.~\citep{balch2019how} compare single-agent market replay against
multi-agent interactive simulation and find that the interactive mode
systematically reorders the leaderboard of public trading algorithms
--- a striking demonstration that the choice of an FTSS simulation backbone can flip
strategy rankings. Rollins and Cliff~\citep{rollins2020which} extend this with a threaded
parallel simulator, scaling ABIDES-style order generation to high agent
counts, and reproduce qualitatively different ``pecking orders'' of
strategies compared with single-agent replay.
    \item \textbf{Counterfactual Tail Scenarios and Stress Testing:} GAN- and diffusion-based synthesizers are increasingly used to
manufacture counterfactual tail scenarios that historical
samples cannot supply. TAIL-GAN~\citep{cont2025tailgan} produces tail
scenarios that satisfy joint VaR/ES elicitability and are consumed by
bank-level stress-testing frameworks; the authors explicitly demonstrate
that the synthesized tails perform well in VaR/ES back-tests where naive
block bootstrap~\citep{politis1994stationary} performs less reliably. Hybrid CGAN for Portfolio
Analysis~\citep{lu2022hybrid} generates market scenarios conditioned on
risk aversion, allowing a portfolio engine grounded in mean--variance optimization~\citep{markowitz1952portfolio} to be re-evaluated against
thousands of hypothetical regimes in seconds. On the macro-finance
side, MacroSynth~\citep{alex2024macroeconomic} conditions on
macroeconomic factors to produce co-occurring crash and bull-run
scenarios, and the authors show that downstream mean--variance and
risk-parity allocations~\citep{maillard2010properties} computed on the synthetic samples exhibit
sign-consistent risk premia relative to the historical record.
Diffusion-based generators are entering the same niche:
CoFinDiff~\citep{tanaka2025cofindiff} is evaluated as a scenario engine
for a portfolio whose weights are re-optimized on each generated
window, and Fin-Denoiser~\citep{wang2024denoiser} supplies high-SNR
scenarios for risk models that are sensitive to data
artifacts.
    \item \textbf{RL Trading-Agent Training Environments:} Perhaps the most visible deployment of FTSS is as a training environment for RL
trading agents. FinRL-Meta~\citep{liu2022finrlmeta} ships near-real
market environments built from Yahoo Finance and CCXT feeds and
demonstrates that DRL agents pre-trained on these synthetic-augmented
environments generalize better to the held-out test year than agents
trained only on the historical window --- a result that is reproduced
across DOW-30, S\&P-500 and crypto-asset universes.
MarS~\citep{li2025mars} extends this idea to the order level by
generating asynchronous event streams, allowing agents to be evaluated
on metrics such as realized spread and adverse-selection cost~\citep{glosten1985bid,huang1996dealer} that are invisible to bar-level environments. Robust Risk-Sensitive RL
Agents~\citep{gao2021robust} stress-test the resulting agents by
perturbing the synthetic environment, showing that risk-aware training
reduces performance variance by an order of magnitude across random
seeds. Collectively, these works establish FTSS as the substrate for
``sim-to-real'' transfer in financial RL.
    \item \textbf{Privacy-Preserving Data Sharing and Regulatory Compliance:} Synthetic financial data is a recognized route to overcome the friction
between data sharing and the privacy constraints imposed by GDPR, CCPA,
and the equivalent Chinese PIPL. Balch et al.~\citep{balch2024six} propose the Six Levels of
Privacy framework and demonstrate empirically that synthetic equities, options and LOB
samples generated by TimeGAN, QuantGAN, and diffusion variants preserve
aggregate utility (Sharpe ratios, correlation matrices, tail-event
counts) while reducing vulnerability to membership-inference attacks~\citep{shokri2017membership} to
near-baseline. Boudewijn et al.~\citep{boudewijn2023privacy} formalize the corresponding
evaluation protocol that quantifies the privacy/utility frontier. On
the regulatory side, Balch et al.~\citep{balch2024six} further argue that FTSS pipelines can
produce synthetic benchmark datasets for third-party model validation
without exposing proprietary positions, a direction that has begun to
attract policy and supervisory attention in public-sector pilot studies.
This shift reframes FTSG not only as a research artifact but as
compliance infrastructure.
\end{itemize}

% --- 5.3.4 Cross-cutting ---------------------------------------------
\subsection{Cross-cutting Applications: Synthetic Datasets as Benchmarks}

Beyond the per-task applications above, FTSG has produced a small but
rapidly maturing ecosystem of benchmark datasets that are themselves
reusable scientific infrastructure. TSGBench~\citep{ang2023tsgbench}
provides paired real/synthetic time-series collections for GOOGL and FX
series and is consumed by downstream papers as a standardized fidelity
benchmark. CTBench~\citep{ang2025ctbench} extends this to Binance
cryptocurrency markets, where extreme volatility makes synthetic-data
quality both harder to achieve and more consequential.
FinTSB~\citep{hu2025fintsb} and FinTSBridge~\citep{wang2025fintsbridge}
package millions of Chinese A-share, NYSE and NASDAQ trajectories
together with pre-defined train/valid/test splits, lowering the cost of
entry for new FTSG research and making FTSE/FTSI results directly
comparable. These benchmarks invert the typical deployment pipeline:
rather than synthesizing data to fit a model, the model is now fitted
to a benchmark whose provenance, statistics and license are publicly
auditable. This is a subtle but important shift for reproducibility and
regulatory acceptance.

In summary, FTSE, FTSI, and FTSS are not merely three academic
formulations of the same underlying problem. Each maps onto a
distinct, value-generating workflow in industry. FTSE plugs into
decision engines (trading agents, portfolio optimizers, risk models);
FTSI into data-engineering layers (data cleaning, augmentation for
tabular classifiers); and FTSS into simulation infrastructure (RL
training, stress testing, privacy-preserving sharing). The applications
in this section collectively motivate the breadth of design choices
catalogued in the taxonomy and task-specific generation subsections.

\section{Evaluation Metrics and Protocols}
\label{sec:evaluation}

\subsection{Why Generic Generation Metrics Are Insufficient}
\label{sec:evaluation_overview}

Evaluation remains one of the most critical, yet under-standardized, aspects of financial time-series generation. In conventional supervised learning or computer vision tasks, performance is often adequately measured by generic metrics like Mean Squared Error (MSE), Fréchet Inception Distance (FID)~\citep{heusel2017gans}, or visual realism. However, FTSG involves multiple competing objectives where visual similarity or pointwise accuracy does not equate to financial validity.

A synthetic sequence might achieve a low MSE or MAE against a ground-truth trajectory, yet entirely fail to preserve crucial dynamics such as volatility clustering or tail-risk behavior, limiting its usefulness for stress testing. Conversely, generic metrics cannot evaluate whether generated data improves a trading agent's performance in a downstream simulation. Financial data's noise, non-stationarity, and regime-dependent nature demand that evaluation protocols go beyond generic reconstruction. In this section, we systematically organize evaluation practices into five dimensions, culminating in a unified evaluation checklist.

\subsection{Fidelity-Oriented Assessment}
A primary objective of Financial Time-Series Generation (FTSG) is to approximate the underlying multivariate data-generating distribution closely. Fidelity-oriented evaluation rigorously quantifies the statistical divergence between the synthetic sequences $\hat{\mathbf{X}}$ and the empirical observations $\mathbf{X}$ across four mathematical dimensions:
\begin{itemize}
    \item \textbf{Distributional Similarity:} Evaluates whether the model captures the marginal distributions of returns or prices through optimal transport and probabilistic divergences. The 1-Wasserstein distance~\citep{villani2009optimal,arjovsky2017wgan} between the empirical distribution $\mathbb{P}_r$ and the generated distribution $\mathbb{P}_g$ measures the minimum cost required to transform one distribution into the other:
    \begin{equation}
        W_1(\mathbb{P}_r, \mathbb{P}_g) = \inf_{\gamma \in \Pi(\mathbb{P}_r, \mathbb{P}_g)} \mathbb{E}_{(x,y)\sim \gamma}[\|x-y\|]
    \end{equation}
    where $\Pi(\mathbb{P}_r, \mathbb{P}_g)$ is the set of all joint distributions with marginals $\mathbb{P}_r$ and $\mathbb{P}_g$. Additionally, the maximum mean discrepancy (MMD)~\citep{gretton2012kernel} evaluates distances in a reproducing kernel Hilbert space (RKHS)~\citep{aronszajn1950theory} $\mathcal{H}$ with kernel $k$:
    \begin{equation}
        \text{MMD}^2(\mathbb{P}_r, \mathbb{P}_g) = \mathbb{E}[k(x, x')] + \mathbb{E}[k(y, y')] - 2\mathbb{E}[k(x, y)]
    \end{equation}
    where $x, x' \sim \mathbb{P}_r$ and $y, y' \sim \mathbb{P}_g$.

    \item \textbf{Temporal Dependence:} Financial data are fundamentally sequential, requiring generators to capture auto-regressive dynamics and lead--lag relationships. This is verified by comparing the Autocorrelation Function (ACF) of generated returns $\hat{r}_t$ with empirical returns $r_t$ at lag $k$:
    \begin{equation}
        \rho_k = \frac{\text{Cov}(r_t, r_{t-k})}{\text{Var}(r_t)}
    \end{equation}
    The Mean Absolute Error (MAE) between empirical and synthetic ACF vectors serves as a standard metric for temporal fidelity.

    \item \textbf{Cross-Sectional Dependence:} In multivariate generation, the covariance structure among assets dictates portfolio-level risk. Cross-sectional fidelity is evaluated via the Frobenius norm between the empirical correlation matrix $\Sigma_r$ and the synthetic correlation matrix $\Sigma_g$:
    \begin{equation}
        \mathcal{E}_{corr} = \|\Sigma_r - \Sigma_g\|_F = \sqrt{\sum_{i=1}^N \sum_{j=1}^N (\sigma_{r, ij} - \sigma_{g, ij})^2}
    \end{equation}

    \item \textbf{Spectral and Frequency-Domain Similarity:} Checks that cyclical macroeconomic patterns and the low signal-to-noise ratio are maintained by applying the fast Fourier transform (FFT)~\citep{cooley1965algorithm} to convert sequences into the frequency domain. Comparing Power Spectral Density (PSD) penalizes generators that produce over-smoothed, frequency-deficient signals.
\end{itemize}

\subsection{Financial Validity Assessment}
A distinctive requirement of FTSG is that generated sequences must adhere to established financial theories and empirical ``stylized facts''---recurrent non-linear statistical regularities observed across financial markets~\citep{cont2001empirical}. Evaluation should test four core properties:
\begin{itemize}
    \item \textbf{Heavy Tails and Kurtosis:} Financial returns are non-Gaussian, exhibiting excess kurtosis and fat tails. To quantify a generator's ability to produce extreme tail events (e.g., black swan crashes), researchers measure sample kurtosis $\kappa = \frac{\mathbb{E}[(r_t - \mu)^4]}{\sigma^4}$ and estimate the tail index $\alpha$ via the Hill estimator~\citep{hill1975simple}. Ordering upper-tail observations as $X_{(1)} \ge X_{(2)} \ge \dots \ge X_{(n)}$, the Hill estimator for threshold $k$ is:
    \begin{equation}
        \hat{\alpha} = \left( \frac{1}{k} \sum_{i=1}^k \ln X_{(i)} - \ln X_{(k+1)} \right)^{-1}
    \end{equation}
    The synthetic sequence must yield an $\hat{\alpha}$ closely matching historical data.

    \item \textbf{Volatility Clustering:} Documented by Mandelbrot~\citep{mandelbrot1963variation} and systematized by Cont~\citep{cont2001empirical}, large price variations tend to be followed by large variations. A valid generator must replicate this slow-decaying variance memory, verified by checking that $\rho_k(|r_t|) > 0$ (or for $r_t^2$) persists over extended lags $k$.

    \item \textbf{Leverage Effect:} The asymmetric phenomenon~\citep{black1976studies,cont2001empirical} wherein negative returns increase future volatility more severely than positive returns of equal magnitude, quantified via the cross-correlation between past returns and future squared returns at lag $\tau > 0$:
    \begin{equation}
        L(\tau) = \text{Corr}(r_t, r_{t+\tau}^2)
    \end{equation}
    A financially valid synthetic dataset must exhibit $L(\tau) < 0$ for small $\tau$.

    \item \textbf{Tail Risk Preservation (VaR and ES):} Synthetic data used for institutional stress-testing must not underestimate market risk. Generative fidelity is audited using Value-at-Risk (VaR) and Expected Shortfall (ES)~\citep{acerbi2002coherence,acerbi2014expected}. For confidence level $1 - \alpha$ (e.g., $99\%$), VaR is the return quantile and ES is the conditional expected loss:
    \begin{equation}
        \text{VaR}_\alpha = \inf \{ z \in \mathbb{R} \mid \mathbb{P}(r_t \le z) \ge 1 - \alpha \}, \quad
        \text{ES}_\alpha = \mathbb{E}[r_t \mid r_t \le \text{VaR}_\alpha]
    \end{equation}
    Significant deviations between empirical and synthetic VaR/ES indicate dangerous smoothing of downside risk.
\end{itemize}

\subsection{Downstream Utility Assessment}
To bridge theoretical machine learning metrics and practical finance, an increasingly adopted paradigm evaluates generated data by utility in executing downstream financial tasks:
\begin{itemize}
    \item \textbf{Forecasting Improvement (TSTR vs. TRTR):} Evaluates the generator as a data augmentation engine. A predictive model $f_\theta$ is trained on generated data $\hat{\mathbf{X}}$ and evaluated on real out-of-sample data $\mathbf{X}_{test}$. This train-on-synthetic/test-on-real (TSTR) performance~\citep{esteban2017real} is compared against the train-on-real/test-on-real (TRTR) baseline; TSTR error approaching or surpassing TRTR demonstrates strong generative utility.
    \item \textbf{Trading-Agent Training and Simulation:} Deploys the generative model as an interactive market environment to train reinforcement learning (RL) trading agents across millions of synthetic episodes. Utility is quantified by out-of-sample real-market performance via the annualized Sharpe ratio ($SR$)~\citep{sharpe1994sharpe} and maximum drawdown ($MDD$):
    \begin{equation}
        SR = \frac{\mathbb{E}[R_p - R_f]}{\sqrt{\text{Var}(R_p)}}, \quad MDD = \max_{\tau \in (0, T)} \left( \frac{\max_{t \in (0, \tau)} P_t - P_\tau}{\max_{t \in (0, \tau)} P_t} \right)
    \end{equation}
    where $R_p$ is portfolio return, $R_f$ is the risk-free rate, and $P_t$ is portfolio value at time $t$.
\end{itemize}

\subsection{Robustness, Controllability, and Privacy}
As generative architectures---particularly foundation models and diffusion models---grow more sophisticated, evaluation protocols must audit three advanced dimensions:
\begin{itemize}
    \item \textbf{Regime Robustness:} Generic metrics averaged over long horizons obscure context-specific failures. Robustness evaluation partitions test data into discrete regimes (e.g., low-volatility bull markets vs. high-volatility crashes) using hidden Markov models (HMMs)~\citep{rabiner1989tutorial,hamilton1989new} or variance thresholds, auditing stability across regime boundaries.
    \item \textbf{Conditional Consistency:} For multimodal or controllable generation (e.g., text-to-market or target-volatility synthesis), evaluation quantifies semantic alignment by measuring the correlation between the conditioning input (e.g., a target VaR level) and the realized metric in the generated sequence, verifying that the generator does not ignore the prompt.
    \item \textbf{Privacy Leakage and Memorization Risk:} A core motivation for FTSG is reducing privacy risk under regulations such as GDPR. To verify that a model has not memorized proprietary training records, the distance-to-closest-record (DCR) statistic~\citep{bindschaedler2017plausible} is computed:
    \begin{equation}
        \text{DCR}(\hat{x}) = \min_{x \in \mathbf{X}_{train}} \|\hat{x} - x\|_2
    \end{equation}
    A DCR distribution peaking near zero signals severe privacy leakage. Models trained with differential privacy (DP)~\citep{dwork2006differential,dwork2014algorithmic} are further audited against their $(\epsilon, \delta)$-DP bounds to quantify the privacy--utility trade-off.
\end{itemize}

\subsection{A Unified Checklist}
The lack of standardized evaluation frequently leads to contradictory claims regarding state-of-the-art performance in FTSG. To resolve this, we formalize a unified evaluation checklist mapping the aforementioned metrics to their appropriate problem formulations. As detailed in Table~\ref{tab:evaluation_checklist}, researchers must construct a composite evaluation protocol: for instance, an \textit{imputation} model may prioritize pointwise accuracy (MSE) and temporal coherence, whereas a \textit{market simulation} architecture must be audited against stylized facts (kurtosis and Ljung--Box tests~\citep{ljung1978measure} for temporal dependence) and downstream utility (TSTR). No single metric is sufficient; financial validity emerges only at the intersection of distributional fidelity, economic logic, and practical applicability.

\subsection{Emerging Trends and Benchmarking}
The evaluation of synthetic financial data is rapidly transitioning from isolated generic metrics toward standardized benchmark platforms. We categorize these emerging trends into three primary directions:
\begin{enumerate}
    \item \textbf{Conditional Specificity and Scenario-Based Evaluation:} Standard distribution-matching metrics often fail to verify whether a conditional generator respects its conditioning metadata (e.g., market regimes or macroeconomic textual prompts). Narasimhan and Jiang~\citep{narasimhan2024timeweaver} introduced \textit{TimeWeaver}, together with specificity metrics that explicitly penalize models for failing to reproduce metadata-specific features.
    \item \textbf{Market Microstructure and LOB Standardization:} High-frequency tick data and Limit Order Books (LOB) require specialized protocols due to asynchronous arrivals and strict cross-feature constraints. Zhong et al.~\citep{lobench2025} introduced \textit{LOBench} on China A-share market data, establishing unified preprocessing pipelines and baselines to evaluate queue dynamics and volume imbalances.
    \item \textbf{Full-Pipeline Workflows and Multimodal Reasoning:} Modern benchmarks evaluate synthetic data within broader economic workflows. Jiang et al.~\citep{finmaster2025} proposed \textit{FinMaster} with a \textit{FinSim} module testing privacy-compliant synthetic data for corporate auditing and accounting, while Yu et al.~\citep{tsrbench2026} introduced \textit{TSRBench} to stress-test LLM reasoning over time series---revealing that strong semantic reasoning does not automatically guarantee context-aware numerical generation.
\end{enumerate}

\begin{table}[t]
\centering
\scriptsize
\caption{A Unified Evaluation Checklist for Financial Time-Series Generation.}
\label{tab:evaluation_checklist}
\resizebox{\textwidth}{!}{
\begin{tabular}{p{3.5cm} p{5.5cm} p{3.5cm} p{4cm}}
\toprule
\textbf{Evaluation Dimension} & \textbf{Key Metrics / Methods} & \textbf{Primary Task Suitability} & \textbf{Reflects Financial Validity?} \\
\midrule
\textbf{Point-wise Accuracy} & MSE, MAE, RMSE, MAPE & Extrapolation, Imputation & Low (Ignores market dynamics) \\
\textbf{Distributional Fidelity} & Wasserstein Distance, MMD, KL Divergence, Cross-Correlation & Synthesis, Extrapolation & Medium (Captures static shapes) \\
\textbf{Stylized Facts} & ACF of squared returns, Tail Index, Kurtosis, Leverage effect tests & Synthesis, Simulation & High (Domain-specific realism) \\
\textbf{Downstream Utility} & Train-on-Synthetic, Test-on-Real (TSTR); Train-on-Real, Test-on-Real (TRTR); Sharpe Ratio of trained agents; VaR/ES accuracy & All Tasks & High (Practical applicability) \\
\textbf{Privacy \& Security} & Distance-to-Closest Record (DCR), Differential Privacy $\epsilon$ & Synthesis (Data Sharing) & N/A (Focuses on compliance) \\
\bottomrule
\end{tabular}
}
\end{table}

\section{Public Datasets and Benchmarks}
\label{sec:datasets}

\subsection{Raw Sources and Modalities}
\label{sec:data_resources}

The empirical foundation of Financial Time-Series Generation (FTSG) relies on the quality, granularity, and structure of the underlying data. Unlike static image datasets, financial data is continuous, highly non-stationary, and prone to hidden biases. Financial time series exhibit drastically different statistical signatures depending on the asset class and sampling frequency, falling into four distinct raw modalities:
\begin{itemize}
    \item \textbf{Equities and Market Indices:} Individual stocks (e.g., AAPL, TSLA) and aggregate indices (e.g., S\&P 500, CSI 300) sampled at daily or minutely frequencies. Serving as primary testbeds for unconditional synthesis and extrapolation, they exhibit pronounced \textit{volatility clustering}, \textit{fat-tailed distributions}~\citep{cont2001empirical}, and \textit{regime-shifting non-stationarity}~\citep{hamilton1989new}.
    \item \textbf{High-Frequency Microstructure Data:} Limit order books (LOB), tick-by-tick trades, and Level-2 quotes recorded at millisecond or microsecond granularity~\citep{ohara1995market,gould2013limit}. Generation is challenging due to asynchronous event arrivals and strict spatial constraints (e.g., bids strictly below asks, queue-volume execution rules), yet essential for interactive multi-agent trading simulators.
    \item \textbf{Macroeconomic and Fixed-Income Data:} Low-frequency indicators (monthly or quarterly) such as Treasury yield curves, Consumer Price Index (CPI), and Gross Domestic Product (GDP). The primary challenge is severe data sparsity and imputing missing values across shifting long-term economic cycles.
    \item \textbf{Alternative Data and Textual Metadata:} Macroeconomic news headlines, central bank policy texts, earnings call transcripts, and social media sentiment~\citep{tetlock2007giving,loughran2011liability}, which augment numerical series for training controllable generators and scenario-guided market simulators.
\end{itemize}

\subsection{Curated Databases and APIs}
Historically, raw financial data is fragmented and optimized for human visualization. To support large-scale ingestion for deep generative models, researchers routinely rely on three classes of curated sources:
\begin{itemize}
    \item \textbf{Institutional and Academic Repositories:} Wharton Research Data Services (WRDS), the Center for Research in Security Prices (CRSP), and Compustat~\citep{wrds,crsp,compustat} mitigate survivorship bias~\citep{brown1992survivorship}; FRED (Federal Reserve Economic Data)~\citep{fred} provides macroeconomic series; and CSMAR~\citep{csmar} supplies comprehensive Chinese A-share trading records.
    \item \textbf{Open-Source and Developer APIs:} Yahoo Finance and Investing.com~\citep{yahoofinance,investingcom} (often accessed via \texttt{yfinance}~\citep{yfinance}) provide accessible daily series, while Alpha Vantage, Alpaca, and Polygon.io~\citep{alphavantage,alpaca,polygon} deliver programmatic high-frequency historical streams.
    \item \textbf{Cryptocurrency Exchanges:} 24/7 trading and open APIs on platforms such as Binance and CoinMarketCap~\citep{binance,coinmarketcap} provide granular tick and volume data capturing extreme volatility events ideal for stress-testing generative models.
\end{itemize}

\subsection{Standardized Benchmarks and Evaluation Suites}
Historically, FTSG research relied on ad-hoc, proprietary data slices, hindering reproducibility and fair model comparison. The emergence of unified benchmark platforms---including FinTSB~\citep{hu2025fintsb}, GIFT-Eval~\citep{aksu2024gifteval}, TFB~\citep{qiu2024tfb}, FinTSBridge~\citep{wang2025fintsbridge}, TSGBench~\citep{ang2023tsgbench}, and CTBench~\citep{ang2025ctbench}---encapsulates large multi-asset collections, pre-defined chronological splits, and standardized evaluation protocols (e.g., masking ratios for imputation, prompt templates for forecasting). By providing a ``level playing field,'' these suites help disentangle algorithmic improvements from data-mining advantages (summarized in Table~\ref{tab:datasets}).

\subsection{Practical Issues in Dataset Construction}
Constructing financial datasets for generative models is fraught with domain-specific pitfalls; any generative architecture will learn and amplify structural biases in its training data. Five issues require careful mitigation:
\begin{enumerate}
    \item \textbf{Survivorship Bias:} Datasets including only currently active assets omit bankrupt or delisted firms~\citep{brown1992survivorship}, causing generative models to synthesize artificially optimistic trajectories and underestimate default risk.
    \item \textbf{Look-Ahead Bias in Alignment:} Using historically \textit{revised} macroeconomic releases (e.g., revised GDP figures published months later) rather than point-in-time unrevised data~\citep{lopezdeprado2018advances} leaks future information into the generator.
    \item \textbf{Chronological Splitting vs. Random Masking:} Unlike i.i.d.\ image splits, financial series require chronological, purged, or embargoed temporal partitions~\citep{lopezdeprado2018advances} to prevent overlapping-window leakage. Similarly, random masking in imputation often fails to reflect realistic missingness mechanisms~\citep{rubin1976inference} such as contiguous exchange halts.
    \item \textbf{Asynchronous Frequencies and Missingness:} Assets trading across global exchanges with distinct hours and holidays yield non-synchronous observations~\citep{hayashi2005covariance}; naive forward-padding injects artificial zero-volatility flatlines and spurious cross-sectional correlations.
    \item \textbf{Market Regime Imbalance:} Historical data are dominated by low-to-medium volatility regimes~\citep{hamilton1989new}. Without regime-aware sampling, models suffer severe class imbalance and fail to synthesize realistic crisis episodes (e.g., the 2020 COVID-19 shock~\citep{ramelli2020feverish}).
\end{enumerate}

\begin{table}[t]
\centering
\scriptsize
\caption{Summary of Recent Financial Time-Series Generation Benchmarks.}
\label{tab:datasets}
\resizebox{\textwidth}{!}{%
\begin{tabular}{p{3.5cm} c p{4.5cm} c c}
\toprule
\textbf{Dataset / Benchmark} & \textbf{Tasks} & \textbf{Primary Data Sources} & \textbf{Split Ratio} & \textbf{Scale (Approx.)} \\
\midrule
\textbf{FinTSB} \citep{hu2025fintsb} & Extrapolation / Imputation & Chinese A-share, NYSE, NASDAQ & 7:1:2 & 150M points \\
\rowcolor{iclrRowTint}
\textbf{GIFT-EVAL} \citep{GIFT-EVAL} & Forecasting & 27 datasets (Stock, Crypto, FX, etc.) & Various & 144,380 series \\
\textbf{TFB} \citep{TFB} & Forecasting & Broad finance domain & Various & 2.1M series \\
\rowcolor{iclrRowTint}
\textbf{FinTSBridge} \citep{wang2025fintsbridge} & Extrapolation / Imputation & S\&P 500, NASDAQ, FTSE, CSI 300 & 7:1:2 & 86,978 series \\
\textbf{TSGBench} \citep{ang2023tsgbench} & Synthesis / Simulation & GOOGL, Global Exchanges & 9:0:1 & 13,213 series \\
\textbf{CTBench} \citep{ang2025ctbench} & Synthesis & Cryptocurrencies on Binance & 9:0:1 & 530 series \\
\textbf{FinMultiTime} \citep{FinMultiTime} & Extrapolation & S\&P 500, HS 300 & N/A & 6M points \\
\bottomrule
\end{tabular}%
}
\end{table}

\section{Open Challenges and Future Directions}
\label{sec:challenges}
\label{sec:discussion}

Despite rapid advancements in financial time-series generation, several fundamental challenges remain unresolved at the intersection of generative artificial intelligence and empirical financial econometrics. Bridging the gap between statistical expressiveness and market validity requires addressing four core bottlenecks:

\begin{enumerate}
    \item \textbf{Causal and Invariant Representation Learning.} Current FTSG models often learn spurious correlations specific to a particular market environment or training window, lacking explicit disentanglement between true causal drivers (e.g., central bank policy shifts) and coincidental patterns (e.g., temporary dominance of a specific trading algorithm). Consequently, models relying on i.i.d.\ assumptions degrade substantially under novel out-of-distribution (OOD) market regimes~\citep{arjovsky2019invariant, peters2016causal}. Future frameworks should treat distinct market regimes (e.g., high vs.\ low volatility) as separate training environments and adopt environment-invariant objectives such as Invariant Risk Minimization (IRM)~\citep{arjovsky2019invariant}, building on early forecasting evidence that representation invariance improves cross-regime robustness~\citep{cao2023irm}.

    \item \textbf{Econometrically Bounded Generation.} Purely data-driven generative models (standard GANs~\citep{goodfellow2014gan} and diffusion models~\citep{ho2020ddpm,song2021score}) can replicate historical empirical distributions without guaranteeing adherence to market microstructure or stochastic process theory~\citep{cont2001empirical}, risking arbitrage violations or non-mean-reverting volatility. Inspired by Physics-Informed Neural Networks (PINNs)~\citep{raissi2019physics}, future work should pursue \textit{econometrically bounded} generation---embedding economic priors such as geometric Brownian motion (GBM)~\citep{black1973pricing}, stochastic volatility dynamics, or jump-diffusion processes~\citep{merton1976option} directly into generative objectives, extending recent GBM-constrained score-matching diffusion designs~\citep{tanaka2025cofindiff} to capture richer stylized facts.

    \item \textbf{Multi-Modal Financial Time-Series Generation.} Most existing FTSG models synthesize numerical series in isolation, neglecting the exogenous multi-modal signals driving real markets (e.g., macroeconomic announcements triggering discrete order flows that reshape implied volatility surfaces). Future research should advance along two complementary fronts:
    \begin{itemize}
        \item \textit{Cross-modal conditioned generation:} Encoding heterogeneous signals---central bank communications, limit order book states, and earnings call transcripts~\citep{gholamrezaei2023conditioning, T2S, lozano2023dual}---within a unified representation space to steer trajectories beyond narrow textual prompts~\citep{Time-LLM, liu2025calf}.
        \item \textit{Joint multi-modal generation:} Simultaneously synthesizing linked data streams (order books, financial headlines, and derivative prices) so generators natively capture cross-modal causal dependencies and lead--lag structure~\citep{lozano2023dual} critical for simulating high-impact events like flash crashes.
    \end{itemize}

    \item \textbf{Online Adaptation under Regime Shifts.} Even zero-shot time-series foundation models remain vulnerable to concept drift triggered by evolving economic cycles and regulatory changes, causing static generators to degrade over time. To adapt without ``catastrophic forgetting''~\citep{mccloskey1989catastrophic, zenke2017continual}, two avenues are particularly promising:
    \begin{itemize}
        \item \textit{Bayesian continuous learning:} Applying Streaming Variational Bayes~\citep{nguyen2017variational} to incrementally update the generator's latent space as live market observations arrive.
        \item \textit{Online reinforcement learning:} Framing generation within an online RL loop~\citep{moody2001learning} where real-time distributional fidelity rewards enable rapid calibration to abrupt regime shifts without full retraining.
    \end{itemize}
\end{enumerate}

\subsection{Limitations and Concluding Outlook}
While this survey synthesizes 131 studies spanning 2021 to early 2026, two structural limitations characterize the current empirical literature: (i) existing benchmarks remain disproportionately concentrated in liquid equity and cryptocurrency markets, with comparatively scarce standardized suites for fixed income, credit derivatives, and illiquid alternative assets; and (ii) the absence of universally accepted, open-source matching-engine simulators hinders apples-to-apples comparisons of downstream execution utility. Nonetheless, our two-level taxonomy, curated data catalog, and multi-dimensional evaluation protocol provide a structured foundation for researchers and practitioners developing next-generation financial generative models.
\section{Conclusion}
\label{sec:conclusion} 
\label{sec:11}
This survey presents a systematic review of the financial time-series generation (FTSG) landscape. Our main contribution is a two-level taxonomy that unifies the field across both task-oriented and technique-driven dimensions, providing a structured framework for future studies.
Furthermore, we characterize the data resources by categorizing them into raw sources, curated databases, and carefully designed benchmarks. By outlining promising directions for addressing the unique challenges in this domain, we hope this work offers critical insights and advances the research community.

\subsubsection*{Data Availability}
The datasets generated and/or analyzed during the current study are not publicly available because the literature retrieval query logs and systematic extraction coding tables contain reviewer annotations and are subject to licensing restrictions on the underlying subscription databases. They are available from the corresponding author on reasonable request. All benchmark datasets, curated databases, and public APIs reviewed and analyzed in this survey (including FinTSB, TFB, TSGBench, CTBench, FinTSBridge, WRDS, CRSP, and FRED) are derived from published literature and publicly accessible repositories as referenced in Section~\ref{sec:datasets}.

\subsubsection*{Code Availability}
This work is a systematic literature survey and did not generate custom algorithmic codebases or software artifacts. All generative models, benchmark evaluation suites, and foundational model repositories discussed are publicly accessible via their respective cited publications and open-source repositories as cataloged throughout the manuscript. We maintain a curated, continuously updated paper list and resource repository at \url{https://github.com/Lafitte1573/Awesome-FinTS-Generation}.

\subsubsection*{Acknowledgements}
The authors would like to thank the colleagues and members of the research group for constructive discussions that contributed to refining the scope and taxonomy of this survey.

\subsubsection*{Funding}
The authors declare that no funds, grants, or other financial support were received during the preparation of this manuscript.

\subsubsection*{Author Contributions}
Y. Zhang: Conceptualization, Methodology, Writing -- Original Draft. J. Duan: Validation, Formal analysis, Writing -- Review \& Editing. Y. Zou: Validation, Formal analysis, Writing -- Review \& Editing. K. Feng: Supervision, Project administration. J. Xiao: Supervision, Project administration. All authors reviewed, discussed, and approved the final submitted version of the manuscript.

\subsubsection*{Competing Interests}
The authors declare no competing financial or non-financial interests.

\bibliography{ultimate_complete}
\bibliographystyle{iclr2027_conference}

\end{document}